\pdfoutput=1
\documentclass{article}

\usepackage[preprint]{icwm}
\usepackage[utf8]{inputenc}
\usepackage[T1]{fontenc}
\usepackage{hyperref}
\usepackage{url}
\usepackage{booktabs}
\usepackage{amsfonts}
\usepackage{amsmath}
\usepackage{amssymb}
\usepackage{nicefrac}
\usepackage{microtype}
\usepackage{xcolor}
\usepackage{graphicx}
\usepackage{subcaption}
\usepackage{algorithm}
\usepackage{algorithmic}
\usepackage{multirow}
\usepackage{makecell}
\usepackage{pifont}

\newcommand{\method}{LaFreeWM}
\newcommand{\lewm}{LeWM}
\newcommand{\dinowm}{DINO-WM}
\newcommand{\noisy}{Garrido et~al.\ (Noisy)}
\newcommand{\methodm}{LaFreeWM+M}

\title{LaFree World Model: Label-Free Pretraining for Action-Conditioned JEPA World Models}

\author{%
  \textbf{Ciem Cornelissen} \qquad \textbf{Sam Leroux} \qquad \textbf{Pieter Simoens}\\
  IDLab, Department of Information Technology\\
  Ghent University -- imec, Belgium\\
  \texttt{\{ciem.cornelissen, sam.leroux, pieter.simoens\}@ugent.be}
}

\hypersetup{
  hidelinks,
  pdfauthor={Ciem Cornelissen, Sam Leroux, Pieter Simoens},
  pdftitle={LaFree World Model: Label-Free Pretraining for Action-Conditioned JEPA World Models}
}

\begin{document}

\maketitle

\begin{abstract}
World models that plan from images usually need an action label for every step of every episode.
\method{} needs labels for only a few: it trains a compact encoder and latent dynamics model end to end on unlabeled video and learns real actions afterwards.
An inverse model names the change between two frames with a discrete code, which takes the place of the action and teaches the encoder to keep track of the agent.
With labels for 1\% of the episodes, \method{} solves 75\% of planning tasks across four benchmarks.
The \lewm{} baseline, trained on labeled episodes alone, reaches 64 to 66\%, even with all episodes labeled.
On PushT, where the agent is small, \method{} more than doubles its success.
When every episode has its own background photo, such models learn the photo instead of the agent, and planning fails.
A second label-free target, the visible change between two frames, fixes this: on three benchmarks, average success returns close to the level without photos.
The model is as compact as \lewm{} and plans at least 70 times faster than \dinowm{}.
\end{abstract}

\section{Introduction}
\label{sec:intro}

A world model predicts what an agent's actions will do, and a planner can search it for actions that reach a goal~\citep{ha2018world,lecun2022path}.
Joint-embedding predictive architectures (JEPAs) do this in a compact latent space: they predict the embedding of the next image instead of its pixels.
\lewm{}~\citep{lewm2026} trains such a model end to end from images with two losses and plans tens of times faster than models on large frozen encoders such as \dinowm{}~\citep{dinowm2024}.
Their dynamics models need the action that was taken at every step of every training episode.
Video without actions is far easier to collect.

We ask how much of a planning world model can be learned from video alone, before any action label is seen.
The obvious recipe is to infer a \emph{latent action} from two consecutive frames with an inverse dynamics model (IDM) and to train the dynamics model on it~\citep{schmidt2024lapo,bruce2024genie}.
In a JEPA whose encoder is trained at the same time, this recipe fails in two ways.
The IDM sees the next embedding, which is exactly what the dynamics model has to predict, so it can pass that embedding on~\citep{schmidt2024lapo}; prediction becomes almost perfect and planning collapses.
And because encoder and codes are learned together, all codes can be used equally often and still say little about how the state changes.
\method{} avoids both with a small discrete codebook and a decoder that ties each code to the next state (Section~\ref{sec:method}).

\begin{figure}[t]
\centering
\includegraphics[width=\linewidth]{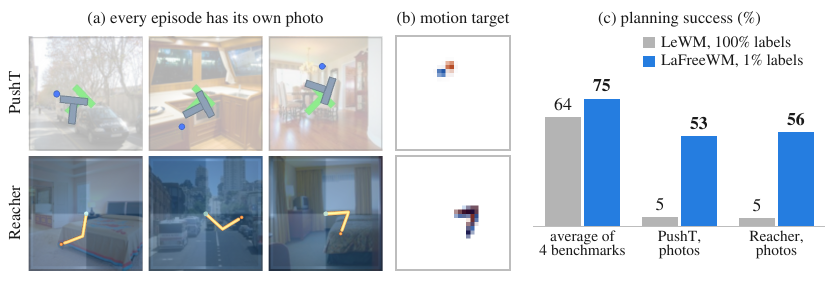}
\caption{\textbf{(a)} In our harder benchmark, every episode has its own faint background photo; the test photos are new. \textbf{(b)} The label-free motion target: where the image gets brighter (orange) or darker (blue) between two frames. \textbf{(c)} \method{} with labels for 1\% of the episodes against \lewm{} with labels for all of them, averaged over the four usual benchmarks (left), and on PushT and Reacher with photos. With photos, \method{} uses the motion target and \lewm{} does not; the target repairs \lewm{} too (Table~\ref{tab:motion_main}).}
\label{fig:teaser}
\end{figure}

A second question turns out to matter more: what makes the encoder keep track of the agent, the object that the actions control?
A JEPA is free to describe whatever is easy to predict, and what never changes within an episode is the easiest~\citep{sobal2022slow}.
In the four benchmarks we use, every episode shows the same scene, and this freedom does little harm, except on PushT, where the agent is small.
There, the gradients of our IDM keep it in the embedding, much like inverse-dynamics losses on true actions do~\citep{ivashkov2026smwm,strohm2026plannable,toso2026unstable}.
If each episode has its own background, the freedom is fatal (Figure~\ref{fig:teaser}).
The encoder describes the background, planning succeeds in about 5\% of the tasks on PushT and Reacher, and neither latent actions nor, for \lewm{}, true actions for all episodes help.
We therefore add a target that comes from the pixels instead of the encoder: where the image gets brighter or darker between two frames.
A static background cancels in this target, and it needs no label.

\paragraph{Contributions.}
\begin{itemize}
\item \textbf{A world model that learns from video first and gets its actions later.} \method{} trains encoder, inverse model, and dynamics model jointly without action labels, and is then trained on 1--10\% labeled episodes. With 1\% labels it solves more tasks on average than \lewm{} with all labels. With the same labels it is far ahead of \lewm{} on PushT, slightly ahead on Cube, about level on TwoRoom, and behind on Reacher.
\item \textbf{What latent actions need in an end-to-end JEPA.} Without the codebook the inverse model copies the next state; without the decoder the codes are used just as evenly, yet planning suffers; without gradients into the encoder a small agent fades from the embedding.
\item \textbf{A label-free repair for varying backgrounds.} With a photo behind every episode, \lewm{} and \method{} both fail. The motion target restores planning in both on PushT and Reacher, and in \method{} on TwoRoom, with 1\% labeled episodes. It has a cost on Cube, which we report.
\end{itemize}

\section{Related Work}
\label{sec:related}

\paragraph{JEPA world models and what they keep.}
JEPAs~\citep{lecun2022path} predict future embeddings instead of pixels.
\dinowm{}~\citep{dinowm2024} predicts the patch features of a frozen DINOv2 encoder~\citep{oquab2024dinov2}.
PLDM~\citep{pldm2024} and \lewm{}~\citep{lewm2026} train the encoder as well; \lewm{} needs only a prediction loss and SIGReg~\citep{maes2025sigreg}, which keeps the embeddings close to a Gaussian.
Such models prefer features that change slowly: \citet{sobal2022slow} show that a background fixed within each episode makes a JEPA ignore the moving object, and recent work reports the same for \lewm{} with textures or photos behind the scene~\citep{karmann2026motionjepa,chen2026motion}.
The remedies we know of train on true actions at every step.
Some add an inverse-dynamics loss on them~\citep{ivashkov2026smwm,zhang2026deltajepa,boylan2026acmtm,strohm2026plannable,toso2026unstable,liu2026grounded}, also with a separate part of the state for what the agent cannot control~\citep{byrd2026cfjepa}.
Others use motion: MotionJEPA~\citep{karmann2026motionjepa} predicts an embedding of the difference image, and \citet{chen2026motion} contrast the predicted state with other frames of the same episode, guided by optical flow.
TC-LeWM~\citep{liu2026tclewm} applies SIGReg to what changes within a short window and improves imitation learning.
We ask for the same robustness when there are no actions.

\paragraph{Latent actions.}
Inverse models have long served exploration~\citep{pathak2017curiosity} and representation learning~\citep{agrawal2016learning}.
Genie~\citep{bruce2024genie} learns discrete latent actions for interactive video generation, and LAPO~\citep{schmidt2024lapo} uses them to pretrain policies that need few labels.
Many methods follow this path to policies or vision-language-action models~\citep{ye2024lapa,tharwat2025lawm,liang2025clam,lee2026mvplam,zhang2026clap,sun2026vlajepa} or to generative world models~\citep{gao2025adaworld,wang2025cola,zhang2024prelar,gao2026dreamdojo,jang2025dreamgen,ye2026dreamzero}.
Latent actions suffer when more than the agent changes in the video; LAOM~\citep{nikulin2025laom} adds a few true actions and Olaf-World~\citep{jiang2026olaf} aligns them with the features of a frozen encoder.
DynaMo~\citep{cui2024dynamo} is closest in how the encoder is trained: jointly with an inverse and a forward model, without labels. It then freezes the encoder for imitation, whereas we plan with the dynamics model, which must predict the future without having been told it by the latent action.
Closest in purpose are world models that learn latent actions first and plan later.
\citet{garrido2026latent} train an IDM and a dynamics model on a frozen V-JEPA~2 encoder~\citep{assran2025vjepa2} and learn a controller from real to latent actions.
OpenNWM~\citep{nie2026opennwm} replaces latent by real actions after pretraining, as we do, in a diffusion model for navigation on a frozen image autoencoder.
CLAW~\citep{ayalew2026claw} trains latent actions and a video diffusion model together, keeps the future out of the actions with an adversarial loss, and finds real actions by looking up labeled examples.
\citet{alles2025latent} mix labeled and unlabeled trajectories for offline reinforcement learning.
In \method{}, the inverse model also trains the compact encoder in which we plan, and Section~\ref{sec:results:ablations} shows that this coupling matters.

\section{Method}
\label{sec:method}

\subsection{Overview}
\label{sec:method:overview}

\begin{figure}[t]
\centering
\includegraphics[width=\linewidth]{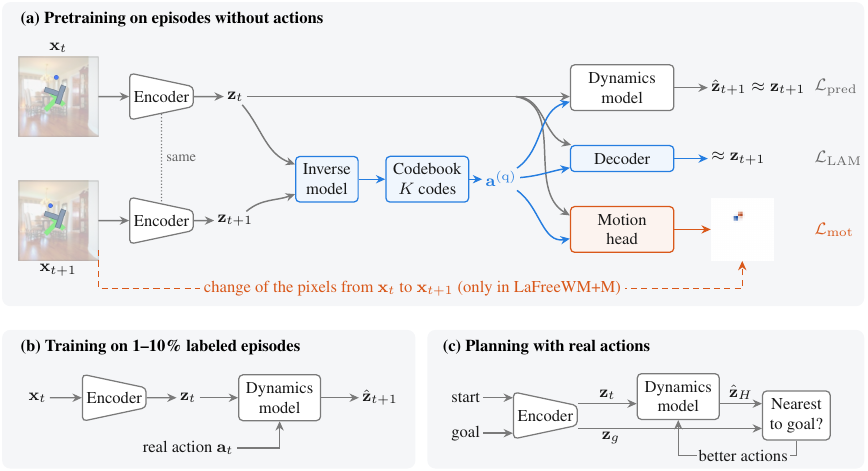}
\caption{\method{}. \textbf{(a)} The inverse model names the transition between two frames with one of $K$ codes, and the dynamics model receives the code in place of the action. The decoder ties codes to the next state. Where backgrounds vary, a motion head (orange) also predicts which pixels change. SIGReg and two smaller losses are not drawn. \textbf{(b)} The blue and orange parts are removed and real actions take the place of the codes. \textbf{(c)} The planner searches over real actions.}
\label{fig:architecture}
\end{figure}

\method{} has three stages (Figure~\ref{fig:architecture}): pretraining on episodes without actions, training on a few labeled episodes, and planning.
Encoder and dynamics model are those of \lewm{}~\citep{lewm2026}.
A ViT-Tiny maps an image $\mathbf x_t$ to one embedding $\mathbf z_t \in \mathbb{R}^{192}$ (its CLS token), and a 6-layer causal transformer predicts $\mathbf z_{t+1}$ from the past embeddings and an action, which enters through adaptive layer normalization.

\subsection{Label-free pretraining}
\label{sec:method:loss}

\paragraph{Inverse model and codebook.}
The inverse model reads two consecutive embeddings and outputs a vector $\mathbf a^{(\mathrm{raw})}\in\mathbb{R}^{24}$, which is replaced by the nearest of $K$ codebook entries $\mathbf e_j$~\citep{vandenoord2017neural}:
\begin{equation}
\mathbf a^{(\mathrm{raw})} = f_{\mathrm{IDM}}([\mathbf z_t; \mathbf z_{t+1}]),
\quad
\mathbf a^{(\mathrm q)} = \mathbf a^{(\mathrm{raw})} + \operatorname{sg}\!\left[\mathbf e_k - \mathbf a^{(\mathrm{raw})}\right],
\quad
k = \arg\min_j \|\mathbf a^{(\mathrm{raw})} - \mathbf e_j\|_2 ,
\label{eq:vq}
\end{equation}
where $\operatorname{sg}$ stops gradients.
$f_{\mathrm{IDM}}$ is a 12-layer transformer with its own weights that reads the two embeddings, with a small MLP on top (Appendix~\ref{app:idm_head}).
The codebook follows an exponential moving average of the vectors assigned to it, and gradients pass through the quantization unchanged.
A code carries at most $\log_2 K$ bits about the transition ($6$ for $K=64$):
\begin{equation}
I(\mathbf x_t,\mathbf x_{t+1}; \mathbf a^{(\mathrm q)} \mid \mathbf z_t) \leq H(k) \leq \log_2 K .
\label{eq:vq_bound}
\end{equation}
This is what stops the inverse model from handing the next embedding to the dynamics model.

\paragraph{Tying codes to transitions.}
A latent-action-model (LAM) decoder predicts the next embedding from the code and a summary $\mathbf c_t$ of the past embeddings (their mean, passed through a small layer), and a small network $f_\phi$ predicts the direction of the change from the code alone:
\begin{equation}
\mathcal L_{\mathrm{LAM}} = \bigl\|\operatorname{LAM}(\mathbf c_t, \mathbf a^{(\mathrm q)}) - \operatorname{sg}[\mathbf z_{t+1}]\bigr\|_2^2 ,
\qquad
\mathcal L_{\mathrm{JEPA}} = 1 - \cos\!\left(f_\phi(\mathbf a^{(\mathrm q)}),\, \operatorname{sg}[\mathbf z_{t+1}-\mathbf z_t]\right).
\label{eq:lam}
\end{equation}
Section~\ref{sec:results:ablations} shows what each of them contributes.

\paragraph{Full objective.}
With the prediction loss $\mathcal L_{\mathrm{pred}} = \|\hat{\mathbf z}_{t+1}-\mathbf z_{t+1}\|_2^2$ and SIGReg from \lewm{} and the commitment loss $\mathcal L_{\mathrm{commit}} = \|\mathbf a^{(\mathrm{raw})} - \operatorname{sg}[\mathbf e_k]\|_2^2$, pretraining minimizes
\begin{equation}
\mathcal L = \mathcal L_{\mathrm{pred}} + 0.09\,\mathcal L_{\mathrm{SIGReg}} + \mathcal L_{\mathrm{LAM}} + 0.25\,\mathcal L_{\mathrm{JEPA}} + 0.25\,\mathcal L_{\mathrm{commit}} .
\label{eq:full_loss}
\end{equation}
On TwoRoom, SIGReg has a smaller weight (Appendix~\ref{app:tworoom_retuned}).
Gradients reach the encoder through both inputs of the inverse model and through $\mathbf c_t$.
The inverse model can name a transition only if the embeddings show it, so its gradients push the encoder to keep what moves (Figure~\ref{fig:gradient_flow}, Appendix~\ref{app:architecture}).

\subsection{A target from the pixels}
\label{sec:method:motion}

Every prediction target in Eq.~\ref{eq:full_loss} is computed from the encoder's own embeddings.
Consider an encoder that describes only the background.
Within an episode its embedding never changes, so prediction is perfect and there is no transition to name.
If all episodes share one scene, all embeddings are then equal, which SIGReg penalizes.
If every episode has its own background, the backgrounds alone can spread the embeddings as SIGReg asks, and no loss objects.
We therefore add a target that the encoder cannot choose.
Let $\mathbf d_t = (\mathbf x_{t+1}-\mathbf x_t)/(\mathbf x_{t+1}+\mathbf x_t+\epsilon)$ be the local contrast change between two frames, with pixel values in $[0,1]$ and $\epsilon=8/255$.
The motion map $\mathbf m_t\in\mathbb{R}^{2\times28\times28}$ holds its positive and negative parts, averaged over colors and $8\times8$ pixels and divided by one constant per dataset, so that its mean square is 1 (Figure~\ref{fig:teaser}b).
A small MLP $g_\psi$ predicts it from the embedding and the code:
\begin{equation}
\mathcal L_{\mathrm{mot}} = \tfrac{1}{2\cdot28\cdot28}\bigl\| g_\psi(\mathbf z_t, \mathbf a^{(\mathrm q)}) - \mathbf m_t \bigr\|_2^2 .
\label{eq:motion}
\end{equation}
Pixels that do not change contribute nothing to $\mathbf d_t$, and to predict where the image changes, the model has to know where the agent is.
\methodm{} is \method{} with $\lambda_{\mathrm{mot}}\mathcal L_{\mathrm{mot}}$ added; Appendix~\ref{app:motion} gives the weights.

\subsection{Label training and planning}
\label{sec:method:planning}

After pretraining we keep the encoder and the dynamics model, discard the rest, and give the dynamics model a new input layer for real actions.
All parts are then trained with $\mathcal L_{\mathrm{pred}} + 0.09\,\mathcal L_{\mathrm{SIGReg}}$ on the labeled episodes, 1\% or 10\% of the training set (for every model, actions are scaled with the mean and standard deviation over all training episodes).
The result has the architecture and the planning speed of \lewm{}.
Given a start and a goal image, the cross-entropy method (CEM)~\citep{rubinstein1999cem} searches for the action sequence whose predicted final embedding is closest to the embedding of the goal, $\|\hat{\mathbf z}_H - \mathbf z_g\|_2^2$.

\section{Experimental Setup}
\label{sec:experiments}
\label{sec:exp:env}

\begin{figure}[t]
\centering
\includegraphics[width=0.8\linewidth]{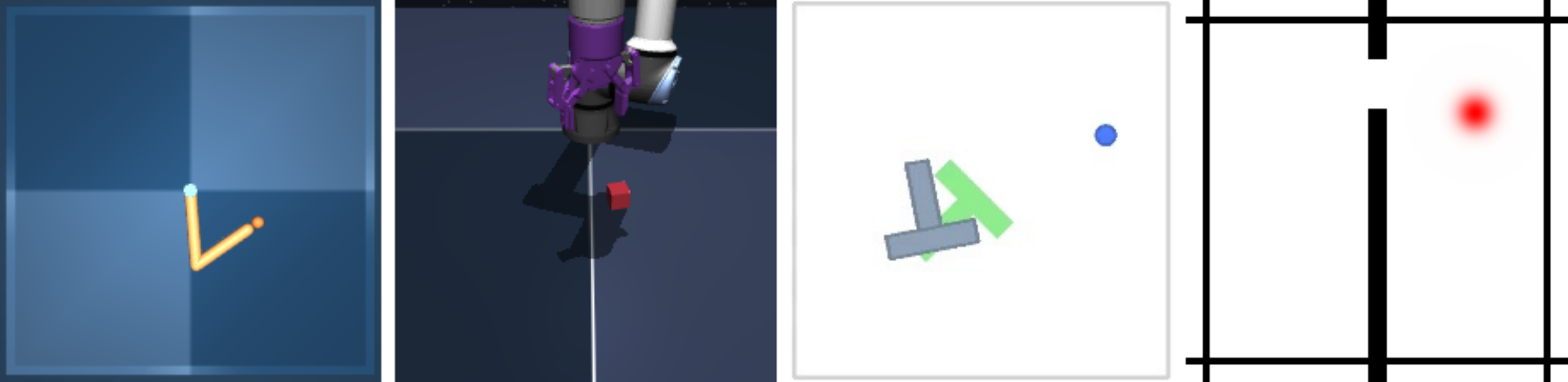}
\caption{The four environments: Reacher, Cube, PushT, and TwoRoom.}
\label{fig:env_overview}
\end{figure}

\paragraph{Environments.}
We use the four benchmarks of \lewm{}: PushT~\citep{chi2023diffusion}, where a small round pusher moves a T-shaped block; TwoRoom, where a dot has to pass a door; Reacher, a two-link arm~\citep{tassa2018dmcontrol}; and Cube, where a robot arm moves a cube~\citep{park2024ogbench} (Figure~\ref{fig:env_overview}, Appendix~\ref{app:scenarios}).
Each comes with offline episodes, that is, videos with the action taken at every step.
In the \emph{photo} versions, every training episode gets its own photo from ADE20K~\citep{zhou2017ade20k}, mixed into the background at 30\% strength and fixed during the episode. Test episodes get photos that were never used in training (Appendix~\ref{app:motion}).

\paragraph{Protocol.}
A task is a start image and a goal image 15 steps later in the same episode, and the planner has 30 steps to reach it.
Unless a result is marked otherwise, every model gets the same 500 tasks per environment, from episodes that no training stage of \method{} has seen.
The tasks are divided over three planner seeds. We report success over all tasks and the standard deviation over these three groups, which describes tasks and planner, not repeated training.
Appendix~\ref{app:paired} lists the paired differences between models with 95\% bootstrap intervals.
The planner looks 3 steps ahead, with 300 candidates and 30 iterations.
One action is one control step here, so a plan covers a fifth of the way to the goal. \citet{lewm2026} group five control steps into one action, plan over the whole distance to the goal, and train five times longer on all labels; success rates in their paper are higher and cannot be compared with ours. With their protocol and their released weights, our evaluation gives $83.0\%$ on PushT (Appendix~\ref{app:scenarios}).

\paragraph{Baselines.}
\label{sec:exp:baselines}
\lewm{} is trained on the same labeled episodes only, or on all episodes with all labels.
The model of \citet{garrido2026latent} uses the same unlabeled and labeled episodes as \method{}, but on a frozen V-JEPA~2-L encoder; we adapted it to these environments and the same planner.
\dinowm{}~\citep{dinowm2024} and PLDM~\citep{pldm2024}, both trained on all labels, are references.
In Table~\ref{tab:main_results}, \lewm{} and \method{} train equally long on the labeled episodes, 200 epochs with 1\% labels and 20 with 10\%. With photos and in the ablations, \method{} trains for only 10 epochs on them.
Appendix~\ref{app:architecture} lists the training settings, and Appendix~\ref{app:tworoom_retuned} the tuning on TwoRoom.

\section{Results}
\label{sec:results}

\subsection{Video first, few labels later}
\label{sec:results:macro1}

\begin{table}[t]
\caption{Planning success (\%), with the standard deviation over three planner seeds, and the average over the four environments. \method{} and \noisy{} first train on all episodes without actions. Bold: best with 1\% and with 10\% labels. $^\dagger$: other test tasks, with the default look-ahead of each model (Appendix~\ref{app:short_schedule}).}
\label{tab:main_results}
\centering
\small
\setlength{\tabcolsep}{4.5pt}
\begin{tabular}{@{}lcccccc@{}}
\toprule
\textbf{Method} & \textbf{Labels} & \textbf{PushT} & \textbf{TwoRoom} & \textbf{Reacher} & \textbf{Cube} & \textbf{Average} \\
\midrule
\lewm{} & 1\% & 16.6{\scriptsize$\,\pm\,$0.5} & \textbf{94.4}{\scriptsize$\,\pm\,$1.4} & \textbf{77.8}{\scriptsize$\,\pm\,$0.5} & 75.0{\scriptsize$\,\pm\,$5.5} & 66.0 \\
\noisy{} & 1\% & 12.6{\scriptsize$\,\pm\,$0.5} & 89.8{\scriptsize$\,\pm\,$2.6} & 14.8{\scriptsize$\,\pm\,$3.7} & 71.0{\scriptsize$\,\pm\,$2.3} & 47.1 \\
\method{} & 1\% & \textbf{53.4}{\scriptsize$\,\pm\,$5.7} & \textbf{94.4}{\scriptsize$\,\pm\,$1.5} & 73.4{\scriptsize$\,\pm\,$4.5} & \textbf{79.8}{\scriptsize$\,\pm\,$2.4} & \textbf{75.3} \\
\midrule
\lewm{} & 10\% & 23.0{\scriptsize$\,\pm\,$1.9} & 91.8{\scriptsize$\,\pm\,$1.6} & \textbf{70.6}{\scriptsize$\,\pm\,$3.0} & 79.8{\scriptsize$\,\pm\,$3.3} & 66.3 \\
\noisy{} & 10\% & 20.4{\scriptsize$\,\pm\,$1.8} & 92.8{\scriptsize$\,\pm\,$1.7} & 52.8{\scriptsize$\,\pm\,$1.0} & 72.8{\scriptsize$\,\pm\,$3.0} & 59.7 \\
\method{} & 10\% & \textbf{63.2}{\scriptsize$\,\pm\,$0.2} & \textbf{95.0}{\scriptsize$\,\pm\,$1.6} & 62.6{\scriptsize$\,\pm\,$1.1} & \textbf{84.4}{\scriptsize$\,\pm\,$2.3} & \textbf{76.3} \\
\midrule
\lewm{} & 100\% & 23.4{\scriptsize$\,\pm\,$2.5} & 84.6{\scriptsize$\,\pm\,$1.8} & 74.0{\scriptsize$\,\pm\,$1.9} & 75.6{\scriptsize$\,\pm\,$5.9} & 64.4 \\
PLDM$^\dagger$ & 100\% & 20.7{\scriptsize$\,\pm\,$4.1} & 80.0{\scriptsize$\,\pm\,$0.0} & 24.0{\scriptsize$\,\pm\,$10.7} & 68.7{\scriptsize$\,\pm\,$2.5} & 48.3 \\
\dinowm{}$^\dagger$ & 100\% & 86.7{\scriptsize$\,\pm\,$3.8} & 99.3{\scriptsize$\,\pm\,$0.9} & 61.3{\scriptsize$\,\pm\,$6.2} & 74.7{\scriptsize$\,\pm\,$6.2} & 80.5 \\
\bottomrule
\end{tabular}
\end{table}

With labels for 1\% of the episodes, \method{} solves $75.3\%$ of the tasks on average, more than \lewm{} with labels for all of them ($64.4\%$, Table~\ref{tab:main_results}).
Among the other models, only \dinowm{} has a higher average, with labels for all episodes and the patch features of a large frozen encoder. One plan takes it $20$ to $43$~s, depending on the implementation. \method{} needs $0.3$~s, because the deployed networks are those of \lewm{} (Appendix~\ref{app:planner_efficiency}).

The gain is not the same everywhere.
On PushT, where the agent is small, \method{} solves about three times as many tasks as \lewm{} with the same labels.
Labels are not what \lewm{} lacks there, since labels for all episodes hardly help it. Section~\ref{sec:results:ablations} shows that its encoder loses the pusher.
On Cube \method{} is ahead by almost $5$ points, on TwoRoom the two are about level, and on Reacher \lewm{} is better by $4$ to $8$ points.
Averaged over these three, the two models are level, so with equal labels the whole average lead comes from PushT. In the other environments \lewm{} is as good with 1\% of the labels as with all of them, which leaves little room for pretraining.
On Reacher, both models even do worse with 10\% of the labels than with 1\%, at about the same number of updates; we do not know why.

The model of \citet{garrido2026latent} learns from the same episodes through a much larger frozen encoder. It does well on TwoRoom and Cube, but solves few of the PushT tasks and needs 10\% labels on Reacher.
Results with longer plans are in Appendix~\ref{app:longer_lewm}.

\subsection{When every episode has its own background}
\label{sec:results:motion}

\begin{table}[t]
\caption{Planning success (\%) when every episode has its own background photo. \lewm{} trains as long on the labels as in Table~\ref{tab:main_results}, \method{} shorter; Appendix Table~\ref{tab:label_length} has both. On Reacher, \method{} and \methodm{} are means of two pretraining runs.}
\label{tab:motion_main}
\centering
\small
\begin{tabular}{@{}lcccc@{}}
\toprule
& \multicolumn{2}{c}{\textbf{PushT, photos}} & \multicolumn{2}{c}{\textbf{Reacher, photos}} \\
\cmidrule(lr){2-3}\cmidrule(l){4-5}
\textbf{Method} & 1\% labels & 10\% labels & 1\% labels & 10\% labels \\
\midrule
\lewm{} & 6.4 & 5.0 & 8.2 & 6.8 \\
\method{} & 6.0 & 6.6 & 5.3 & 5.5 \\
\lewm{} + motion target & 45.2 & 57.6 & 54.8 & 62.0 \\
\methodm{} (with motion target) & \textbf{53.2} & \textbf{64.4} & \textbf{55.7} & \textbf{66.6} \\
\midrule
\lewm{}, 100\% labels & \multicolumn{2}{c}{5.4} & \multicolumn{2}{c}{5.0} \\
\lewm{} + IDM loss on true actions, 100\% labels & \multicolumn{2}{c}{73.0} & \multicolumn{2}{c}{4.4} \\
\bottomrule
\end{tabular}
\end{table}

\paragraph{With the original losses, planning fails.}
With photos, \lewm{} solves only $5$ to $8\%$ of the tasks, and labels for all episodes do not help (Table~\ref{tab:motion_main}).
\citet{karmann2026motionjepa} report nearly the same for \lewm{} with textured backgrounds.
Unlabeled episodes and latent actions do not help either.
The usual remedy, an inverse-dynamics loss on the true actions of all episodes, works on PushT but not on Reacher, where actions are torques that two images hardly show (one run each, loss weight not tuned; Appendix~\ref{app:motion}).

\begin{figure}[t]
\centering
\includegraphics[width=\linewidth]{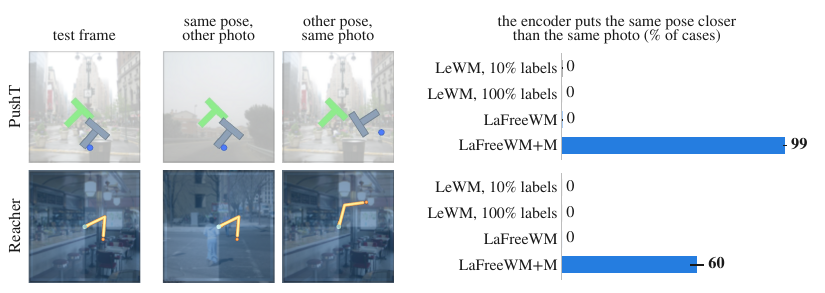}
\caption{Does the encoder follow the agent or the photo? We compare a test frame with two others: one shows the same agent pose in front of another photo, one a clearly different pose in front of the same photo. Without the motion target, the frame with the same photo is practically always closer in the embedding. With it (\methodm{}), the frame with the same pose is closer in most cases. Shares of 2{,}000 cases from 400 held-out episodes, with 95\% intervals.}
\label{fig:swap}
\end{figure}

Figure~\ref{fig:swap} shows why.
Without the motion target, two frames look alike to the encoder when they share the photo, not when they show the same agent pose, and for the models in the figure the agent position cannot be read from the embedding (linear readout, $R^2\approx0$).

\paragraph{The motion target fixes it.}
In \methodm{} the agent position is readable again ($R^2\ge0.96$ on PushT and Reacher), and the same pose now counts more than the same photo.
The photo does not vanish: when two poses differ only slightly, the frame with the same photo is still the closer one (Appendix~\ref{app:motion}).
Planning works again.
Averaged over PushT, Reacher, and TwoRoom, \methodm{} solves $68\%$ of the tasks with 1\% labels and $75\%$ with 10\%; without photos, \method{} solves $74\%$ in both cases (Table~\ref{tab:main_results}).
What is still missing is mostly on Reacher with 1\% labels.

The target also works outside \method{}: \lewm{}, trained on the labeled episodes with the same target, solves about half of the tasks, so most of the gain on PushT and Reacher comes from the target itself.
Pretraining on unlabeled episodes adds to it on PushT; on Reacher the two models are close.
This holds for the short label training. With the long one of \lewm{}, which keeps the target, \methodm{} falls below it on PushT (Appendix Table~\ref{tab:label_length}).
Latent actions still help: pretraining with the target but without them is a little worse on PushT and Reacher and far worse on TwoRoom (Appendix Table~\ref{tab:control_all}).

\paragraph{It is not free.}
The motion target favors whatever changes the most pixels, even when the task depends on something smaller.
On Cube the arm covers far more pixels than the cube, and success with the original images falls by 7 to 8 points, almost only in tasks where the cube has to travel far.
On TwoRoom and Reacher with original images it falls by less than 3 points.
The weight of the target also matters and was chosen per environment. With the other weight we tried, Reacher drops to about $20\%$, and one of seven Reacher runs with the chosen weight did not find the agent either (Appendix~\ref{app:motion}).
We recommend the target when the background varies or the agent is small.

\subsection{What latent actions need in an end-to-end JEPA}
\label{sec:results:ablations}
\label{sec:results:codes}

\begin{figure}[t]
\begin{minipage}[c]{0.57\linewidth}
\centering
\small
\setlength{\tabcolsep}{4pt}
\begin{tabular}{@{}lcc@{}}
\toprule
\textbf{Variant} & \makecell{\textbf{Pusher}\\$R^2$} & \makecell{\textbf{Success}\\(change)} \\
\midrule
\method{} & 0.88 & --- \\
Prediction loss does not train the IDM & 0.89 & $-1.2$ \\
\midrule
IDM, decoder do not train the encoder & 0.80 & $-13.0$ \\
Same, with a separate IDM & 0.76 & $-15.6$ \\
Codes of a finished \method{} model & 0.74 & $-28.2$ \\
Without decoder ($\mathcal L_{\mathrm{LAM}}$) & 0.73 & $-33.4$ \\
Without codebook & 0.42 & $-39.2$ \\
\bottomrule
\end{tabular}
\end{minipage}\hfill
\begin{minipage}[c]{0.41\linewidth}
\centering
\includegraphics[width=\linewidth]{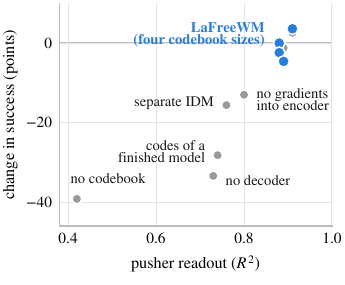}
\end{minipage}
\caption{Parts of \method{} removed one at a time on PushT (10\% labels, 10 epochs of label training, one pretraining run per variant). Pusher $R^2$: how well a small network reads the pusher position from the pretrained encoder. Success: change against \method{} in points. Right: all eleven variants, with \method{} at four codebook sizes in blue. The variants that keep the pusher readable plan well. Absolute values are in Appendix Table~\ref{tab:readout_variants}.}
\label{fig:ablation}
\end{figure}

On PushT the latent action itself makes a large difference, so we take \method{} apart there.
Figure~\ref{fig:ablation} shows what each part does for planning and for the encoder.
The two go together (rank correlation $0.95$ over eleven variants): what helps planning is what keeps the pusher in the embedding.

\paragraph{Without the codebook, the inverse model copies.}
Predictions of the next embedding become almost perfect, and planning success falls to less than a third.
If the inferred actions are shuffled between transitions, this variant can no longer predict anything ($R^2=-0.38$), while \method{} hardly notices ($0.98$): nearly everything the variant knows about the next state came through the action.
At planning time no future frame is available to copy from.
A low prediction error is therefore no sign of a good world model here.

\paragraph{Without the decoder, well-used codes do not plan.}
Removing $\mathcal L_{\mathrm{LAM}}$ leaves the use of the codebook unchanged (about $61$ of $64$ codes effectively in use in both cases), yet success falls by more than half.
Codebook usage, a common health check, therefore does not show whether codes are useful.
The small loss $\mathcal L_{\mathrm{JEPA}}$ cannot replace the decoder, and next to it we find no need for it: without $\mathcal L_{\mathrm{JEPA}}$, success with 10\% labels changes by less than 3 points in every environment, and on PushT with 1\% labels it is higher (Appendix~\ref{app:jepa_loss}).

\begin{figure}[t]
\centering
\includegraphics[width=\linewidth]{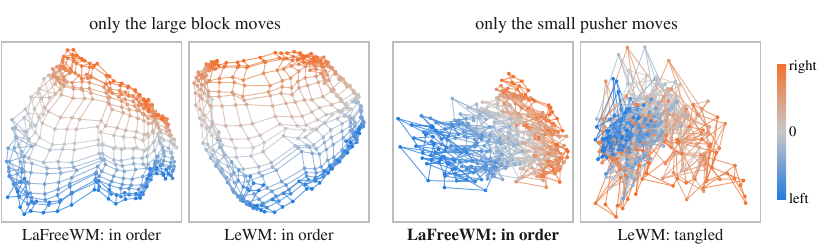}
\caption{The embedding as a map. In one PushT scene, only the block or only the pusher moves over a $21\times21$ grid of positions. Each dot is the embedding of one position (first two principal components), lines connect neighboring positions, and color shows the horizontal position. \method{}, pretrained without labels, keeps both objects in order. \lewm{}, trained with all labels, keeps the large block in order and tangles the small pusher.}
\label{fig:pusht_local_pose_pca}
\end{figure}

\paragraph{Without gradients into the encoder, the pusher fades.}
If only the gradients of the inverse model and the decoder are stopped at the encoder, the codebook stays in full use and success still falls by $13$ points.
Training a new encoder with the codes of a finished, frozen \method{} model, so that no inverse model trains it, halves success.
Much of the benefit therefore comes from training the encoder to infer actions, not from the codes themselves.
The encoder does not carry everything: a new dynamics model, trained on the frozen encoder of \method{}, is about $21$ points worse (Appendix Table~\ref{tab:pusht_controls}).
Figure~\ref{fig:pusht_local_pose_pca} makes the effect visible: \method{} keeps the positions of the pusher in order, and \lewm{} tangles them.

\paragraph{Other ways to use the unlabeled episodes do worse.}
On PushT with 10\% labels, pretraining our dynamics model on the codes of a separately trained LAPO model~\citep{schmidt2024lapo} gives less than half the success of \method{}, and planning with LAPO's own forward model in pixel space stays at least $16$ points behind.
In the other environments LAPO codes and \method{} are closer (Appendix Table~\ref{tab:lapo}).
Training an inverse model on the labeled episodes and labeling all others with it also gives less than half (Appendix Table~\ref{tab:pusht_controls}).

\section{Limitations and Conclusion}
\label{sec:discussion}
\label{sec:conclusion}

\paragraph{Limitations.}
All results are in simulation, and the main comparisons have goals 15 steps away.
Latent actions add clearly to plain video pretraining on PushT; on TwoRoom, Reacher, and Cube with their original images, pretraining on the episodes without them does as well (Appendix~\ref{app:readout}).
Our photos are faint and stand still during an episode. With stronger ones, even a loss on true actions did not make the pusher readable early in training (Appendix~\ref{app:motion}), and moving backgrounds or cameras are untested.
The motion target needs a weight per environment and costs performance on Cube; \lewm{} on TwoRoom with photos and all methods on Cube with photos are not reported here.
Most results rest on one or two pretraining runs.

\paragraph{Conclusion.}
World models need far fewer action labels than they are usually given.
\method{} learns its encoder and its dynamics model from video, with discrete latent actions in the place of real ones, and sees real actions only at the end.
With labels for 1\% of the episodes, it solves more planning tasks on average than \lewm{} with labels for all of them.
It also comes close to \dinowm{}, which relies on a large pretrained encoder and all labels, at a small fraction of the planning time.

Two label-free signals make this work, and both do so by keeping the agent in the embedding.
Inferring a latent action pushes the encoder to represent what moves between two frames, even when the agent is small.
When every episode looks different, predicting the visible change between two frames does the same, and planning works again where the original losses fail completely.
Neither signal needs a label, a pretrained encoder, or a larger model at planning time.

Unlabeled video is abundant, and action labels are not.
Our results suggest an order for learning from both: most of what a planner needs to know about a world can be learned by watching it, and the actions can come last.

\setlength{\bibsep}{4.5pt plus 1pt minus 1pt}
\begin{ack}
C. Cornelissen is funded by the Flanders AI Research programme.
\end{ack}

\clearpage
\appendix

\section{Architecture and training details}
\label{app:architecture}

\subsection{Backbone configuration}

\method{} uses a ViT-Tiny visual encoder and causal transformer dynamics predictor with the following configuration:

\begin{table}[htbp]
\centering
\small
\begin{tabular}{ll}
\toprule
\textbf{Parameter} & \textbf{Value} \\
\midrule
Patch size & 14 \\
Embedding dimension & 192 \\
Encoder depth (layers) & 12 \\
Encoder attention heads & 3 \\
Predictor depth (layers) & 6 \\
Predictor attention heads & 16 \\
Predictor MLP dimension & 2048 \\
Predictor dropout & 0.1 \\
Action latent dimension $d_a$ & 24 \\
History size (PushT, Cube) & 3 \\
History size (TwoRoom, Reacher) & 1 \\
\bottomrule
\end{tabular}
\end{table}

\begin{figure}[htbp]
\centering
\includegraphics[width=\linewidth]{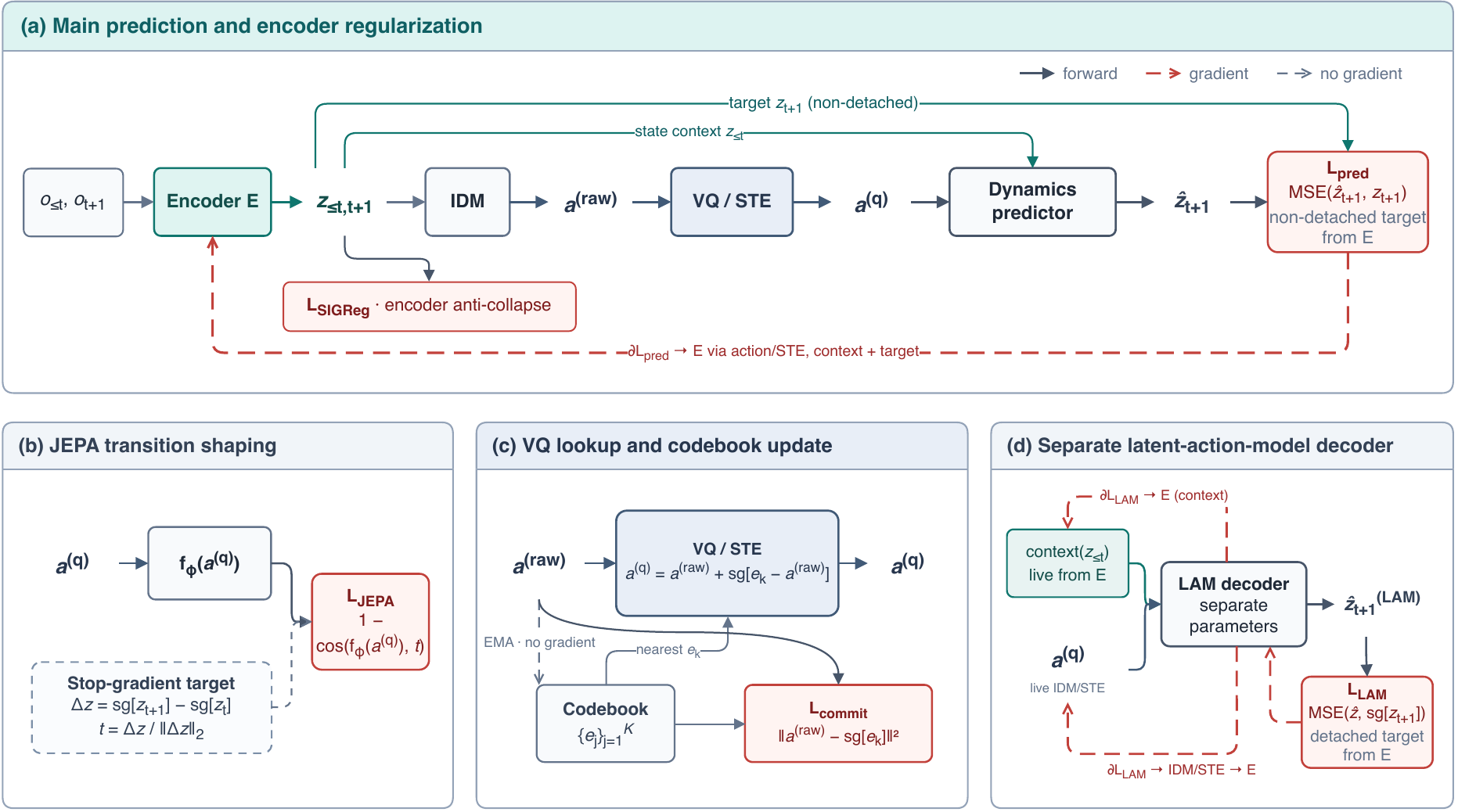}
\caption{Pretraining loss and update paths (IDM: inverse model; VQ: vector quantization with the codebook; STE: straight-through gradient; EMA: moving average). \textbf{(a)} The main prediction loss $\mathcal L_{\mathrm{pred}}$ trains the encoder, predictor, and (via STE) the IDM, while SIGReg regularizes encoder CLS tokens. \textbf{(b)} Auxiliary JEPA directional shaping uses a stop-gradient transition target. \textbf{(c)} VQ uses commitment loss and gradient-free EMA codebook updates. \textbf{(d)} The separate LAM decoder regresses a stop-gradient next-state target while passing gradients to the decoder, IDM (via STE), and encoder (via both the live history context and live IDM inputs).}
\label{fig:gradient_flow}
\end{figure}

\subsection{Inverse dynamics model}
\label{app:idm_head}

$f_{\mathrm{IDM}}$ consists of an IDM-mode token transformer followed by an output projection head.
It forms a two-token sequence from the source and target 192-dimensional CLS embeddings $(\mathbf z_t, \mathbf z_{t+1})$, adds learned source/target segment embeddings, and processes the sequence with a 192-dimensional transformer (12 layers, 3 attention heads, MLP ratio 4) conditioned via AdaLN on a learned mode embedding and a horizon embedding.
Its weights are shared with neither the image encoder nor the dynamics model, so the inverse model reaches the encoder only through the two embeddings.
The two output tokens are flattened and passed through the IDM head---LayerNorm, a $384\to192$ affine layer, GELU, a $192\to24$ affine layer, and a $\tanh$ activation---producing $\mathbf a^{(\mathrm{raw})} \in \mathbb{R}^{24}$ prior to vector quantization.
The LAM decoder normalizes the concatenated 24-dimensional code and 192-dimensional context vector and applies affine layers $216\to384\to192$ with GELU and LayerNorm in between.
The direction head $f_\phi$ has affine layers $24\to384\to192$, also with GELU and LayerNorm in between.
The motion head $g_\psi$ normalizes its input and has affine layers with hidden width 512 and output $2\times28\times28$, again with GELU and LayerNorm.
The \emph{Separate IDM} ablation uses another inverse-dynamics transformer, which reads the whole sequence, and detaches both its input state embeddings and the LAM history context from the visual encoder.

\subsection{Loss weight summary}

\begin{table}[htbp]
\centering
\small
\begin{tabular}{ll}
\toprule
\textbf{Loss term} & \textbf{Weight} \\
\midrule
Next-CLS prediction MSE ($\mathcal L_{\mathrm{pred}}$) & 1.0 \\
SIGReg anti-collapse ($\mathcal L_{\mathrm{SIGReg}}$) & 0.09 \\
LAM decoder loss ($\mathcal L_{\mathrm{LAM}}$) & 1.0 \\
JEPA loss, direction of the change ($\mathcal L_{\mathrm{JEPA}}$) & 0.25 \\
VQ commitment loss ($\mathcal L_{\mathrm{commit}}$) & 0.25 \\
\bottomrule
\end{tabular}
\end{table}

\subsection{Optimization and hyperparameter protocol}

All \method{} variants are trained with AdamW, learning rate $5 \times 10^{-5}$, weight decay $10^{-3}$, gradient clipping at 1.0, and default SIGReg weight $\lambda_{\mathrm{sigreg}}=0.09$.
Label-free pretraining uses batch size 64 and grounding batch size 128.
Component ablations on PushT use codebook size $K=64$, $\lambda_{\mathrm{VQ}}=0.25$, $\lambda_{\mathrm{JEPA}}=0.25$, and $\lambda_{\mathrm{LAM}}=1.0$.
Action-label-free pretraining (\method{} and the constant-action control) and the 100\%-label baselines train for 2 epochs on the full dataset.
Training on the labeled subset has two schedules.
The \emph{long} schedule of Table~\ref{tab:main_results} has 200 epochs on the 1\% subset or 20 epochs on the 10\% subset, about 30{,}000 updates in both cases ($12{,}000$ on TwoRoom); it is the same for \lewm{}, which starts from random weights, and for \method{}, which starts from its pretrained weights.
The \emph{short} schedule has 10 epochs for both models.

Table~\ref{tab:macro1_results} uses environment-specific codebook sizes $K$ selected from $\{8, 16, 64, 128\}$ (full sensitivity in Appendix~\ref{app:codebook_sensitivity}).
Table~\ref{tab:main_results} uses the same sizes except on PushT ($K=64$ instead of $16$).
With the short schedule and a single fixed $K=16$, \method{} stays above label-only \lewm{} at 10\% labels in every environment (Tables~\ref{tab:macro1_results} and~\ref{tab:codebook_sensitivity}).
The sizes in Table~\ref{tab:main_results} are $K=64$ on PushT, $16$ on TwoRoom, $8$ on Reacher, and $128$ on Cube.
Learning rate, weight decay, and default SIGReg weight match the official \lewm{} defaults.
TwoRoom is the exception (Appendix~\ref{app:tworoom_retuned}).
In Table~\ref{tab:macro1_results} the planner looks 3 steps ahead for \method{} and 5 for \lewm{} and PLDM, their respective defaults, with the same samples, iterations, and budget; Appendix~\ref{app:longer_lewm} compares equal look-ahead.

\subsection{VQ bottleneck details}

\method{} updates codebook entries via exponential moving averages (EMA).
For mini-batch assignments $k_i$, cluster counts $N_j$ and latent sums $\mathbf m_j$ update as
\begin{equation}
N_j \leftarrow \gamma N_j + (1-\gamma)\sum_i \mathbf 1[k_i=j],
\qquad
\mathbf m_j \leftarrow \gamma \mathbf m_j + (1-\gamma)\sum_i \mathbf 1[k_i=j]\mathbf a_i^{(\mathrm{raw})},
\end{equation}
with $\mathbf e_j \leftarrow \mathbf m_j / \max(N_j, 10^{-5})$ and $\gamma=0.99$.
The codebook starts from randomly chosen latents of the first batch; unused entries are not reset.
The commitment loss $\mathcal L_{\mathrm{commit}} = \|\mathbf a^{(\mathrm{raw})} - \operatorname{sg}[\mathbf e_k]\|_2^2$ pulls pre-quantized latents toward their assigned prototypes, while the straight-through estimator (Eq.~\ref{eq:vq}) routes downstream gradients to the IDM and encoder.
The \emph{Gradient-updated VQ} row in Table~\ref{tab:main_idm_ablations} replaces EMA updates with direct gradient descent on codebook entries.

\subsection{Action grounding details}

During grounding, the IDM, VQ codebook, LAM decoder, and JEPA transition head are bypassed and discarded.
Raw actions are normalized with the mean and standard deviation over the full training set (two numbers per action dimension, which therefore use actions outside the labeled subset) and mapped to per-step conditioning vectors by a \lewm{}-compatible action embedder: a $1\times 1$ convolution to 10 channels, followed by a two-layer MLP (hidden width $4d_z$, output dimension $d_z=192$) and LayerNorm.
The resulting vectors condition the dynamics predictor through AdaLN.
Grounding minimizes $\mathcal L_{\mathrm{pred}} + \lambda_{\mathrm{sigreg}}\mathcal L_{\mathrm{SIGReg}}$ over the labeled transitions, optimizing the visual encoder, action embedder, and predictor jointly.

The 1\% and 10\% regimes denote episode-level labeled subsets.
With the long schedule, all labeled episodes are used at once.
With the short schedule, for \method{} on PushT, Reacher, and Cube and for the matched PushT component study (Table~\ref{tab:main_idm_ablations}), the 10\% checkpoint is obtained via a cumulative $1\% \to 3\% \to 5\% \to 10\%$ grounding ladder, with each stage initialized from the previous stage and using the same optimizer, learning rate ($5\times 10^{-5}$), weight decay ($10^{-3}$), batch size (128), and 10-epoch schedule across all variants.
Each stage trains only on the episodes it adds (on PushT 169, 336, 336, and 841 of the 16,816 training episodes), so every labeled episode is seen for 10 epochs in total, as for label-only \lewm{}.

\section{Evaluation configuration details}
\label{app:scenarios}

All experiments use dataset frameskip 1 and one primitive action per control step.
\citet{lewm2026} use frameskip 5 with five primitive actions per model step, plans of 25 steps, goals 25 steps away, and 10 training epochs with all labels.
Our \lewm{} with all labels trains for 2 epochs, as many updates as the long label schedule.
Success rates in the two papers therefore answer different questions and should not be compared.
To check our evaluation, we tested the released PushT weights of \citet{lewm2026} in their protocol on 500 tasks from our held-out episodes, with goals 25 steps away and a budget of 50 steps: they solve $83.0\%$ (we do not know on which episodes these weights were trained).
All images are $224\times 224$ RGB.
PushT and Cube are trained with an observation history of 3 frames, TwoRoom and Reacher with 1 frame. In planning, every model starts from the current frame alone.
The datasets contain 18,685 episodes (2.34M frames) for PushT and 10,000 each for TwoRoom (0.92M), Reacher (2.01M), and Cube (2.01M); 90\% of the episodes are used for training.
A PushT task is solved when the joint position error of pusher and block is below 20~px and the block angle is within $20^\circ$; TwoRoom when the agent is within 16~px of the goal; Reacher when every joint angle is within $0.05$~rad; Cube when the cube is within 4~cm.

The main text uses goals $h=15$ steps away. This appendix also reports $h \in \{1, 5, 10\}$: the goal observation is sampled at temporal offset $h$ from the initial observation, while the planner is given execution budgets of $\{5, 10, 20, 30\}$ primitive steps, respectively.
One PushT control uses $h=25$ with 50 steps (Appendix~\ref{app:pusht_controls}).
In Tables~\ref{tab:macro1_results} and~\ref{tab:appendix_multihorizon} we evaluate 50 fixed episode--goal instances per seed. These tasks come from the full offline datasets, so most of them also occur in the training episodes and, at 10\% labels, up to 23 are among the labeled episodes.
The 500 tasks of the main text avoid this: they come from episodes that no training stage of \method{} uses. They are divided over planner seeds 0, 1, and 2.
At $h=15$, we report mean $\pm$ population standard deviation over evaluation seeds 0, 1, and 2; shorter horizons ($h<15$) use seed 0.
Success is cumulative within the budget: an episode succeeds if the goal condition is reached at any step before the budget expires.

\paragraph{Adaptation of Garrido et~al.}
The encoder is a frozen V-JEPA~2 ViT-L, averaged over patches for each frame.
The inverse model is a three-layer MLP on pairs of consecutive frames (4.46M parameters) with a 128-dimensional noisy continuous latent and KL weight $5\times10^{-5}$; the predictor is a 24-layer transformer (1024-dimensional, 16 heads, 322M parameters) trained with an L1 loss.
Both are trained on all episodes without action labels for 2 epochs on clips of 4 frames with batch size 1024.
A controller (40.0M parameters) then learns on the labeled episodes to map the raw action and the current state to the mean latent of the frozen inverse model, with learning rate $10^{-3}$, batch size 256, and 10 epochs.

\section{Additional results}
\label{app:additional_results}

\subsection{Paired differences}
\label{app:paired}

All models of Table~\ref{tab:main_results}, except the two marked references, and of Table~\ref{tab:motion_main} are tested on the same 500 tasks per environment, so we can compare them task by task.
Table~\ref{tab:paired} lists the differences with 95\% bootstrap intervals over tasks.
The intervals describe the choice of tasks, not repeated training.

\begin{table}[htbp]
\caption{Paired differences in planning success (points; positive: \method{} is better) with 95\% bootstrap intervals over the 500 tasks of each environment. On Reacher with photos, \methodm{} is the mean of two pretraining runs.}
\label{tab:paired}
\centering
\small
\resizebox{\linewidth}{!}{%
\begin{tabular}{@{}llccccc@{}}
\toprule
& \textbf{Labels} & \textbf{PushT} & \textbf{TwoRoom} & \textbf{Reacher} & \textbf{Cube} & \textbf{Average} \\
\midrule
\multicolumn{7}{@{}l}{\emph{\method{} against \lewm{} with the same labels}} \\
 & 1\% & $+36.8$ {\scriptsize$[32.2, 41.4]$} & $+0.0$ {\scriptsize$[-1.8, 1.8]$} & $-4.4$ {\scriptsize$[-8.6, -0.2]$} & $+4.8$ {\scriptsize$[1.2, 8.4]$} & $+9.3$ {\scriptsize$[7.5, 11.2]$} \\
 & 10\% & $+40.2$ {\scriptsize$[35.2, 45.2]$} & $+3.2$ {\scriptsize$[1.4, 5.0]$} & $-8.0$ {\scriptsize$[-11.8, -4.4]$} & $+4.6$ {\scriptsize$[1.6, 7.8]$} & $+10.0$ {\scriptsize$[8.2, 11.8]$} \\
\midrule
\multicolumn{7}{@{}l}{\emph{\method{} against \lewm{} with labels for all episodes}} \\
 & 1\% & $+30.0$ {\scriptsize$[25.0, 34.8]$} & $+9.8$ {\scriptsize$[7.0, 12.6]$} & $-0.6$ {\scriptsize$[-5.8, 4.4]$} & $+4.2$ {\scriptsize$[0.4, 7.8]$} & $+10.8$ {\scriptsize$[8.8, 12.9]$} \\
 & 10\% & $+39.8$ {\scriptsize$[35.0, 44.6]$} & $+10.4$ {\scriptsize$[7.6, 13.4]$} & $-11.4$ {\scriptsize$[-16.8, -6.2]$} & $+8.8$ {\scriptsize$[5.8, 12.0]$} & $+11.9$ {\scriptsize$[9.8, 14.0]$} \\
\midrule
\multicolumn{7}{@{}l}{\emph{With photos: \methodm{} against \lewm{} with the motion target}} \\
 & 1\% & $+8.0$ {\scriptsize$[3.4, 12.8]$} & --- & $+0.9$ {\scriptsize$[-3.8, 5.7]$} & --- & --- \\
 & 10\% & $+6.8$ {\scriptsize$[2.4, 11.0]$} & --- & $+4.6$ {\scriptsize$[0.5, 8.7]$} & --- & --- \\
\bottomrule
\end{tabular}}
\end{table}

\subsection{Short label schedule, 150 tasks}
\label{app:short_schedule}

Table~\ref{tab:macro1_results} gives an earlier evaluation in which the models with 1\% or 10\% labels trained for 10 epochs on the labeled episodes (those with all labels for 2) and planned with their own default look-ahead (3 steps for \method{} and \noisy{}, 5 for the others).
It uses 150 tasks drawn from the full datasets.
With so few updates, \lewm{} is far behind at 1\% labels; Table~\ref{tab:main_results} removes this advantage of \method{} by training both equally long.
The ablations, the photo experiments, and the appendix use the short schedule for \method{} unless stated otherwise.

\begin{table}[htbp]
\caption{Planning success (\%) with the short label schedule (10 epochs) and each model's default look-ahead: mean $\pm$ standard deviation over three planner seeds with 50 tasks each.}
\label{tab:macro1_results}
\centering
\small
\begin{tabular}{llcccc}
\toprule
\textbf{Method} & \textbf{Labels} & \textbf{PushT} & \textbf{TwoRoom} & \textbf{Reacher} & \textbf{Cube} \\
\midrule
\lewm{} & 100\% & $30.0 \pm 10.7$ & $92.7 \pm 2.5$ & $62.7 \pm 8.2$ & $77.3 \pm 3.4$ \\
\dinowm{} & 100\% & $86.7 \pm 3.8$ & $99.3 \pm 0.9$ & $61.3 \pm 6.2$ & $74.7 \pm 6.2$ \\
PLDM & 100\% & $20.7 \pm 4.1$ & $80.0 \pm 0.0$ & $24.0 \pm 10.7$ & $68.7 \pm 2.5$ \\
\midrule
\lewm{} & 1\% & $6.7 \pm 0.9$ & $36.7 \pm 5.0$ & $20.0 \pm 4.3$ & $63.3 \pm 7.7$ \\
\noisy{} & 1\% & $13.3 \pm 3.4$ & $90.0 \pm 5.9$ & $6.7 \pm 5.2$ & $60.0 \pm 9.9$ \\
\method{} & 1\% & $\mathbf{33.3 \pm 1.9}$ & $\mathbf{96.7 \pm 1.9}$ & $\mathbf{67.3 \pm 7.4}$ & $\mathbf{70.7 \pm 3.4}$ \\
\midrule
\lewm{} & 10\% & $26.0 \pm 5.7$ & $85.3 \pm 2.5$ & $60.7 \pm 6.2$ & $76.7 \pm 2.5$ \\
\noisy{} & 10\% & $16.0 \pm 8.2$ & $92.7 \pm 5.0$ & $61.3 \pm 1.9$ & $71.3 \pm 2.5$ \\
\method{} & 10\% & $\mathbf{60.7 \pm 3.4}$ & $\mathbf{99.3 \pm 0.9}$ & $\mathbf{70.7 \pm 5.7}$ & $\mathbf{82.0 \pm 7.1}$ \\
\bottomrule
\end{tabular}
\end{table}

\subsection{Multi-horizon results across environments}

Table~\ref{tab:appendix_multihorizon} reports success rates across $h \in \{1, 5, 10, 15\}$ on PushT, Reacher, and Cube, for the models of Table~\ref{tab:macro1_results}.
On TwoRoom we ran the shorter goals only before the SIGReg weight was tuned, so the table leaves it out; Appendix~\ref{app:tworoom_retuned} compares both weights at $h=15$.

\begin{table}[htbp]
\caption{Multi-horizon planning success (\%, $\uparrow$) under frameskip 1. $h=15$: mean $\pm$ population std over three evaluation seeds; $h<15$: seed-0 point estimates.}
\label{tab:appendix_multihorizon}
\centering
\small
\begin{tabular}{lllcccc}
\toprule
\textbf{Env} & \textbf{Method} & \textbf{Labels} & $h=1$ & $h=5$ & $h=10$ & $h=15$ \\
\midrule
\multirow{9}{*}{PushT}
& \lewm{} & 100\% & 88 & 62 & 50 & $30.0 \pm 10.7$ \\
& \dinowm{} & 100\% & 100 & 100 & 100 & $86.7 \pm 3.8$ \\
& PLDM & 100\% & 98 & 60 & 28 & $20.7 \pm 4.1$ \\
\cmidrule(lr){2-7}
& \lewm{} & 1\% & 26 & 30 & 20 & $6.7 \pm 0.9$ \\
& \noisy{} & 1\% & 54 & 38 & 16 & $13.3 \pm 3.4$ \\
& \method{} & 1\% & 96 & 60 & 36 & $33.3 \pm 1.9$ \\
\cmidrule(lr){2-7}
& \lewm{} & 10\% & 86 & 64 & 42 & $26.0 \pm 5.7$ \\
& \noisy{} & 10\% & 74 & 50 & 32 & $16.0 \pm 8.2$ \\
& \method{} & 10\% & 100 & 96 & 78 & $60.7 \pm 3.4$ \\
\midrule
\multirow{9}{*}{Reacher}
& \lewm{} & 100\% & 80 & 34 & 56 & $62.7 \pm 8.2$ \\
& \dinowm{} & 100\% & 98 & 62 & 64 & $61.3 \pm 6.2$ \\
& PLDM & 100\% & 66 & 24 & 26 & $24.0 \pm 10.7$ \\
\cmidrule(lr){2-7}
& \lewm{} & 1\% & 54 & 22 & 26 & $20.0 \pm 4.3$ \\
& \noisy{} & 1\% & 26 & 26 & 18 & $6.7 \pm 5.2$ \\
& \method{} & 1\% & 64 & 64 & 76 & $67.3 \pm 7.4$ \\
\cmidrule(lr){2-7}
& \lewm{} & 10\% & 76 & 40 & 46 & $60.7 \pm 6.2$ \\
& \noisy{} & 10\% & 62 & 44 & 74 & $61.3 \pm 1.9$ \\
& \method{} & 10\% & 68 & 68 & 82 & $70.7 \pm 5.7$ \\
\midrule
\multirow{9}{*}{Cube}
& \lewm{} & 100\% & 100 & 100 & 88 & $77.3 \pm 3.4$ \\
& \dinowm{} & 100\% & 100 & 96 & 88 & $74.7 \pm 6.2$ \\
& PLDM & 100\% & 100 & 94 & 76 & $68.7 \pm 2.5$ \\
\cmidrule(lr){2-7}
& \lewm{} & 1\% & 100 & 80 & 76 & $63.3 \pm 7.7$ \\
& \noisy{} & 1\% & 100 & 94 & 94 & $60.0 \pm 9.9$ \\
& \method{} & 1\% & 100 & 98 & 86 & $70.7 \pm 3.4$ \\
\cmidrule(lr){2-7}
& \lewm{} & 10\% & 100 & 96 & 84 & $76.7 \pm 2.5$ \\
& \noisy{} & 10\% & 100 & 92 & 94 & $71.3 \pm 2.5$ \\
& \method{} & 10\% & 100 & 100 & 94 & $82.0 \pm 7.1$ \\
\bottomrule
\end{tabular}
\end{table}

\subsection{Codebook sensitivity}
\label{app:codebook_sensitivity}

Table~\ref{tab:codebook_sensitivity} reports codebook sensitivity at $h=15$ with 10\% labels.
$K=16$ achieves the strongest overall average across tasks, while $K=8$ peaks on Reacher and $K=128$ on Cube.
TwoRoom is left out, because its codebook sizes were compared before the SIGReg weight was tuned; with the tuned weight we use $K=16$ there.

\begin{table}[htbp]
\caption{\method{} codebook sensitivity at $h=15$ (10\% labels), mean $\pm$ population std over three evaluation seeds.}
\label{tab:codebook_sensitivity}
\centering
\small
\begin{tabular}{cccc}
\toprule
\textbf{Codebook} & \textbf{PushT} & \textbf{Reacher} & \textbf{Cube} \\
\midrule
$K=8$ & $48.7 \pm 5.2$ & $70.7 \pm 5.7$ & $76.7 \pm 5.2$ \\
$K=16$ & $60.7 \pm 3.4$ & $66.7 \pm 9.0$ & $79.3 \pm 6.6$ \\
$K=64$ & $59.3 \pm 8.2$ & $64.7 \pm 4.7$ & $76.0 \pm 5.9$ \\
$K=128$ & $51.3 \pm 3.4$ & $64.7 \pm 2.5$ & $82.0 \pm 7.1$ \\
\bottomrule
\end{tabular}
\end{table}

\subsection{PushT ablations across horizons}
\label{app:pusht_ablations}

Table~\ref{tab:main_idm_ablations} gives the component study at all goal distances, on 150 tasks for $h=15$ and 50 for shorter ones.
Updating the codebook by gradient descent instead of moving averages leaves about $10$ of $64$ codes in use and lowers success to $47.3\%$.
\emph{Separate IDM} cuts all gradients of the inverse-model branch into the encoder, and its codebook collapses as well.
Removing both $\mathcal L_{\mathrm{LAM}}$ and $\mathcal L_{\mathrm{JEPA}}$ is less harmful ($44.0\%$) than removing $\mathcal L_{\mathrm{LAM}}$ alone.
A fresh predictor trained on the frozen encoder of \method{} reaches $35.8\%$, against $25.2\%$ on the encoder of \lewm{} with all labels (Table~\ref{tab:pusht_controls}), so much of the benefit sits in the encoder.

\begin{table}[htbp]
\caption{PushT ablations under a common 10\%-label training and deployment interface: planning success (\%, $\uparrow$) across horizons and effective codebook usage $K_{\mathrm{eff}} = 2^{H(k)}$ (Appendix~\ref{app:latent_code_analysis}).}
\label{tab:main_idm_ablations}
\centering
\small
\setlength{\tabcolsep}{5pt}
\begin{tabular}{@{}llccccc@{}}
\toprule
\textbf{Group} & \textbf{Variant} & $h=1$ & $h=5$ & $h=10$ & $h=15$ & $K_{\mathrm{eff}}$ \\
\midrule
Component & No VQ & 92 & 64 & 26 & $18.0 \pm 3.3$ & N/A \\
& Without LAM & 96 & 80 & 20 & $26.7 \pm 1.9$ & 61.24 \\
& Separate IDM & 98 & 76 & 44 & $40.7 \pm 5.2$ & 3.70 \\
& Gradient-updated VQ & 98 & 88 & 60 & $47.3 \pm 5.2$ & 10.04 \\
& Detached prediction gradient & 100 & 90 & 64 & $56.0 \pm 5.9$ & 62.28 \\
& Without JEPA loss & 100 & 98 & 70 & $58.0 \pm 4.3$ & 44.96 \\
& \method{}, $K=64$ & 100 & 96 & 70 & $59.3 \pm 8.2$ & 61.53 \\
\midrule
Codebook & \method{}, $K=8$ & 98 & 94 & 68 & $48.7 \pm 5.2$ & 7.90 \\
& \method{}, $K=16$ & 100 & 96 & 78 & $60.7 \pm 3.4$ & 15.68 \\
& \method{}, $K=128$ & 96 & 94 & 56 & $51.3 \pm 3.4$ & 121.97 \\
\bottomrule
\end{tabular}
\end{table}

\subsection{Pretraining-seed stability}
\label{app:stability}

We evaluate sensitivity to pretraining initialization on PushT ($h=15$, 10\% labels) across three independent pretraining seeds for four core variants, holding the fine-tuning seed fixed and evaluating over three planner/environment seeds (Table~\ref{tab:pretraining_stability}).
The ranking matches Table~\ref{tab:main_idm_ablations}, with large margins separating \method{} from \emph{Without LAM} and \emph{Without VQ}.

\begin{table}[htbp]
\caption{PushT $h=15$ success (\%) across three independent pretraining seeds (10\% labels, fixed fine-tuning seed).}
\label{tab:pretraining_stability}
\centering
\small
\begin{tabular}{lc}
\toprule
\textbf{Variant} & \textbf{Success across pretraining seeds} \\
\midrule
\method{} ($K=64$) & $54.4 \pm 8.1$ \\
Detached prediction gradient & $50.9 \pm 2.3$ \\
Without LAM & $29.8 \pm 1.9$ \\
Without VQ & $15.8 \pm 2.8$ \\
\bottomrule
\end{tabular}
\end{table}

\subsection{Ablations across environments}
\label{app:ablations_envs}

We extend the PushT component study (Table~\ref{tab:main_idm_ablations}) to the other environments at $h=15$ with 10\% labels.

\paragraph{Comparison with LAPO.}
LAPO~\citep{schmidt2024lapo} trains an inverse model together with a forward model that predicts the next image, without labels.
We use the authors' code and compare two ways to plan with it on 150 held-out tasks per environment (Table~\ref{tab:lapo}).
In \emph{LAPO codes}, our dynamics model and encoder are pretrained on the codes of the frozen LAPO inverse model and then trained on the labeled episodes like \method{}.
In \emph{LAPO in pixels}, a small network maps a real action and the current image to a LAPO code, and the planner rolls out LAPO's own forward model and compares images; the forward model is either trained further on the labeled episodes or kept frozen.
\method{} is ahead on PushT with 10\% labels, by $32.7$ points over LAPO codes (95\% interval $[23.3, 42.0]$) and $22.7$ over LAPO in pixels with further training ($[13.3, 32.7]$); the frozen forward model is $16.0$ points behind.
With 1\% labels it is $9.3$ points ahead of LAPO codes ($[2.0, 17.3]$) and level with LAPO in pixels.
On TwoRoom and Reacher the methods are close, except for the frozen forward model, which is far behind on TwoRoom and with 1\% labels on Reacher, and best on Reacher with 10\%.
On Cube, LAPO codes are $8.7$ points better with 1\% labels ($[3.3, 14.7]$) and level with 10\%, and LAPO in pixels is worse.
On PushT, codes from a separate model therefore do not replace the coupling; in the other environments it matters little which model the codes come from.

\begin{table}[htbp]
\caption{\method{} and LAPO: planning success (\%) with 1\% / 10\% labels at $h=15$ on the same 150 held-out tasks per environment, short label schedule. All models use the default SIGReg weight here, also on TwoRoom.}
\label{tab:lapo}
\centering
\small
\begin{tabular}{lcccc}
\toprule
\textbf{Method} & \textbf{PushT} & \textbf{TwoRoom} & \textbf{Reacher} & \textbf{Cube} \\
\midrule
LAPO codes & 18.0 / 22.7 & 82.7 / 86.7 & 74.0 / 74.0 & 76.0 / 77.3 \\
LAPO in pixels, forward model trained further & 31.3 / 32.7 & 86.0 / 82.0 & 70.0 / 80.0 & 59.3 / 60.7 \\
LAPO in pixels, forward model frozen & 29.3 / 39.3 & 51.3 / 44.7 & 40.0 / 86.7 & 60.0 / 62.7 \\
\method{} & 27.3 / 55.3 & 80.0 / 85.3 & 71.3 / 74.0 & 67.3 / 77.3 \\
\bottomrule
\end{tabular}
\end{table}

\subsubsection{Optional parts: JEPA loss and prediction gradient}
\label{app:jepa_loss}
Two parts of \method{} turn out to be optional: the small JEPA loss ($\mathcal L_{\mathrm{JEPA}}$) and the gradient of the prediction loss into the inverse model.
Table~\ref{tab:component_envs} removes each of them, and both together, on TwoRoom, Reacher, and Cube.
Without one of them, success with 10\% labels falls by at most $2.6$ points; without both, by $1.8$ to $3.4$ points.
With 1\% labels, the model without $\mathcal L_{\mathrm{JEPA}}$ is $7.4$ points better on PushT (95\% interval $[3.0, 11.8]$) and within $1.6$ points of \method{} on the other three.
What the loss does change is how uniform the codes are: the average cosine similarity between the change of the embedding in a held-out PushT transition and the mean direction of its code is $0.58$ with $\mathcal L_{\mathrm{JEPA}}$ and $0.28$ without it (67{,}264 transitions for the mean directions, 7{,}476 for the test).
Planning does not need this.

\begin{table}[htbp]
\caption{Planning success (\%, $\uparrow$) at $h=15$ with 10\% labels over 500 test episodes. Parentheses show paired differences relative to the full model ($\pm$ standard error of the paired difference).}
\label{tab:component_envs}
\centering
\small
\begin{tabular}{lcccc}
\toprule
\textbf{Env} & \textbf{Full} & \textbf{Without JEPA loss} & \textbf{Detached pred.\ grad.} & \textbf{Both} \\
\midrule
TwoRoom & 97.4 & 96.6 ($-0.8 \pm 0.6$) & 96.0 ($-1.4 \pm 0.8$) & 95.6 ($-1.8 \pm 0.7$) \\
Reacher & 65.2 & 62.6 ($-2.6 \pm 2.0$) & 63.6 ($-1.6 \pm 1.9$) & 61.8 ($-3.4 \pm 2.0$) \\
Cube & 84.8 & 84.6 ($-0.2 \pm 1.3$) & 84.8 ($0.0 \pm 1.3$) & 82.2 ($-2.6 \pm 1.4$) \\
\bottomrule
\end{tabular}
\end{table}

\paragraph{Shuffled-action $R^2$ control.}
Supporting the prediction--planning diagnostic in Section~\ref{sec:results:ablations}, we shuffle inferred latent actions across held-out PushT transitions and measure next-embedding $R^2$ normalized by each model's own target variance.
Without VQ, $R^2$ drops from $0.9999$ to $-0.38$; for \method{} ($K=64$), it shifts from $0.991$ to $0.982$.
The low prediction error of the continuous IDM thus comes from copying the target frame.

\subsection{TwoRoom SIGReg sensitivity}
\label{app:tworoom_retuned}

Planning on TwoRoom is sensitive to the SIGReg weight $\lambda_{\mathrm{sigreg}}$ (Table~\ref{tab:main_results} uses $0.005$ for \method{} and, for \lewm{} with 1 and 10\% labels, the better of $0.005$ and its default $0.09$): under the default weight, \method{} improves cross-room navigation but underperforms when the goal lies in the same room.
Table~\ref{tab:macro1_results} therefore reports TwoRoom with the regularization weight selected per method on validation tasks, and grounds \method{} with a $10\times$ lower encoder learning rate (without it, success is $98.7\%$ at 1\% labels and $94.0\%$ at 10\%).
Table~\ref{tab:tworoom_retuned} compares the original runs with the re-tuned ones.
The weights $0.005$, $0.01$, $0.03$, and $0.09$ were tried for \method{} and for \lewm{} at every label level, with the short schedule.
For \lewm{} the search chose $0.09$ with 10\% and with all labels and $0.01$ with 1\%, so \lewm{} with all labels keeps its original entry; on 150 held-out tasks it reaches $82.0\%$ with $0.09$ and $72.7\%$ with $0.005$.
This search used the short schedule. With the long label training of Table~\ref{tab:main_results}, the smaller weight helps \lewm{} as well: on the 500 tasks it goes from $79.6\%$ with $0.09$ to $94.4\%$ with $0.005$ at 1\% labels, and from $82.8\%$ to $91.8\%$ at 10\%. \method{} is $0.0$ (95\% interval $[-1.8, 1.8]$) and $3.2$ points ($[1.4, 5.0]$) above the better value, which is the one in the table.
For PLDM we scaled all regularization terms together and chose a factor of $0.33$; for \noisy{} we varied its own regularization weight and kept the default.
\dinowm{} was not tuned but trained again, because the original model had seen most of the test episodes.
The original runs are tested on tasks from the full dataset and the re-tuned ones, except the unchanged \lewm{} with all labels, on tasks from held-out episodes, so the two columns also differ in their tasks.

\begin{table}[htbp]
\caption{TwoRoom planning success (\%, $\uparrow$) at $h=15$ with the default SIGReg weight (Original) and after re-tuning on validation tasks (Re-tuned, as in Table~\ref{tab:macro1_results}), mean $\pm$ population std over three evaluation seeds.}
\label{tab:tworoom_retuned}
\centering
\small
\begin{tabular}{llcc}
\toprule
\textbf{Method} & \textbf{Labels} & \textbf{Original} & \textbf{Re-tuned} \\
\midrule
\lewm{} & 100\% & $92.7 \pm 2.5$ & $92.7 \pm 2.5$ \\
\dinowm{} & 100\% & $100.0 \pm 0.0$ & $99.3 \pm 0.9$ \\
PLDM & 100\% & $68.7 \pm 9.0$ & $80.0 \pm 0.0$ \\
\midrule
\lewm{} & 1\% & $50.7 \pm 5.2$ & $36.7 \pm 5.0$ \\
\noisy{} & 1\% & $91.3 \pm 5.7$ & $90.0 \pm 5.9$ \\
\method{} & 1\% & $76.7 \pm 10.4$ & $96.7 \pm 1.9$ \\
\midrule
\lewm{} & 10\% & $78.0 \pm 4.9$ & $85.3 \pm 2.5$ \\
\noisy{} & 10\% & $92.7 \pm 5.0$ & $92.7 \pm 5.0$ \\
\method{} & 10\% & $83.3 \pm 9.6$ & $99.3 \pm 0.9$ \\
\bottomrule
\end{tabular}
\end{table}

\subsection{Native-planner efficiency}
\label{app:planner_efficiency}

Table~\ref{tab:planner_efficiency} benchmarks one complete PushT CEM solve on an H200 GPU (horizon 5, 300 candidates, 30 iterations, top-$k$ 30), excluding model loading, simulator stepping, and logging.
Each row uses the respective codebase's native precision and input path.
Because \method{} discards the IDM and auxiliary heads at deployment, its active planning backbone matches \lewm{}'s 18.03M-parameter encoder--predictor architecture; the 27.52M checkpoint count reflects pretraining-only modules stored in the checkpoint, and the latency difference between \method{} and \lewm{} in Table~\ref{tab:planner_efficiency} reflects the native implementations rather than the backbone: with the same planner code and BF16 precision, one solve takes $189$~ms with \method{} and $187$~ms with \lewm{} on an RTX 5090.

\begin{table}[htbp]
\caption{End-to-end native-planner measurements on H200 (mean $\pm$ population std over three per-process medians). Each row uses its native implementation precision (BF16 for \method{} and \noisy{}; FP32 for reference \lewm{}, PLDM, and \dinowm{}). \method{}'s 27.52M checkpoint count includes bypassed pretraining-only modules; active deployment parameters match \lewm{} (18.03M).}
\label{tab:planner_efficiency}
\centering
\small
\begin{tabular}{lrrrrr}
\toprule
\textbf{Planner} & \textbf{Precision} & \textbf{Params.} & \textbf{Latency (s)} & \textbf{Peak GiB} & \textbf{Relative} \\
\midrule
\method{} & BF16 & 27.52M & $0.287 \pm 0.008$ & 0.43 & $1.00\times$ \\
\noisy{} & BF16 & 376.75M & $0.700 \pm 0.012$ & 0.85 & $2.44\times$ \\
\lewm{} & FP32 & 18.03M & $2.885 \pm 0.086$ & 0.46 & $10.06\times$ \\
PLDM & FP32 & 18.03M & $2.996 \pm 0.017$ & 0.46 & $10.44\times$ \\
\dinowm{} & FP32 & 52.32M & $42.627 \pm 0.164$ & 17.82 & $148.60\times$ \\
\dinowm{} cached control & FP16 & 52.32M & $20.126 \pm 0.005$ & 15.83 & $70.16\times$ \\
\bottomrule
\end{tabular}
\end{table}

\subsection{PushT controls on 500 held-out tasks}
\label{app:pusht_controls}

The 500 fixed tasks of each environment come from episodes that are excluded from label-free pretraining and from all grounding stages.
PushT consists of many noisy replays of a smaller set of human demonstrations, so these tasks are new replays, but other replays of the same demonstrations occur in training.
Table~\ref{tab:pusht_controls} repeats the central PushT comparisons on these tasks; the 100\%-label \lewm{} encoder is the one of Table~\ref{tab:macro1_results}, whose training may include them.
With goals 25 instead of 15 steps away (150 tasks), 10\%-label \method{} reaches $32.0\%$, against $4.7\%$ for constant action and $8.7\%$ for 100\%-label \lewm{}.

To see whether the copying shortcut needs an encoder that can adapt, we also pretrain \method{} with and without the codebook on a frozen encoder (that of the constant-action control).
The prediction $R^2$ with the right and with shuffled codes is $0.992$ and $0.987$ with the codebook, $0.998$ and $0.965$ without it.
With joint training and no codebook the shuffled value is $-0.38$.
Both frozen variants plan about as well as the constant-action control, which leaves little room to see a benefit of the codebook in planning.

\begin{table}[htbp]
\caption{PushT success (\%, $\uparrow$) at $h=15$ on 500 held-out tasks, one pretraining run per entry. Top: full pretraining and grounding. Bottom: each pretrained encoder is frozen and the same fresh predictor is trained on the 10\% labeled episodes.}
\label{tab:pusht_controls}
\centering
\small
\begin{tabular}{lcc}
\toprule
\textbf{Variant} & \textbf{1\% labels} & \textbf{10\% labels} \\
\midrule
\method{} ($K=64$) & 29.0 & 56.4 \\
\method{}, trained again & 27.2 & 56.6 \\
Inverse-model gradients stop at the encoder & 20.8 & 43.4 \\
No codebook & --- & 17.2 \\
Encoder frozen during pretraining, with codebook & 17.6 & 26.0 \\
Encoder frozen during pretraining, no codebook & 17.2 & 25.0 \\
Pseudo-labels from an inverse model trained on the labeled episodes & 24.2 & 26.6 \\
\midrule
Frozen encoder of \method{} & --- & 35.8 \\
Frozen encoder of \lewm{}, 100\% labels & --- & 25.2 \\
Frozen encoder of constant action & --- & 23.2 \\
\bottomrule
\end{tabular}
\end{table}

\subsection{Planner look-ahead}
\label{app:longer_lewm}

Table~\ref{tab:main_results} plans 3 steps ahead, except for the marked references, whereas \lewm{} uses 5 by default.
Table~\ref{tab:longer_lewm} compares both look-aheads, with longer-trained \lewm{} and the short schedule for \method{}, on 150 held-out tasks per environment. These are not the tasks of Table~\ref{tab:macro1_results}, and with so few tasks single entries differ: \method{} with 10\% labels solves $44.7\%$ of the PushT tasks here at look-ahead 3, $60.7\%$ in Table~\ref{tab:macro1_results}, and $60.0\%$ of the 500 tasks (Table~\ref{tab:readout_variants}).
\method{} stays ahead on PushT at both look-aheads and both label levels.
On Reacher, longer-trained \lewm{} is ahead by 9 to 12 points; on Cube the two are close.
With 10\% labels, \method{} beats 100\%-label \lewm{} in every environment at look-ahead 5, and in all but Reacher ($66.0\%$ vs.\ $75.3\%$) at look-ahead 3.

\begin{table}[htbp]
\caption{Success (\%, $\uparrow$) at $h=15$ on 150 held-out tasks per environment, the same for all models, planning 3 / 5 steps ahead. Label-only \lewm{} trains for 200 epochs (1\% labels) or 20 epochs (10\%). \method{} uses the models of Table~\ref{tab:macro1_results}. On TwoRoom only \method{} uses the re-tuned settings.}
\label{tab:longer_lewm}
\centering
\small
\begin{tabular}{llcccc}
\toprule
\textbf{Method} & \textbf{Labels} & \textbf{PushT} & \textbf{TwoRoom} & \textbf{Reacher} & \textbf{Cube} \\
\midrule
\lewm{} & 100\% & 26.0 / 32.7 & 80.0 / 88.0 & 75.3 / 51.3 & 74.7 / 74.7 \\
\midrule
\lewm{}, longer training & 1\% & 18.7 / 16.7 & 75.3 / 88.7 & 80.0 / 67.3 & 73.3 / 75.3 \\
\method{} & 1\% & 31.3 / 28.0 & 97.3 / 98.7 & 71.3 / 56.7 & 71.3 / 76.0 \\
\midrule
\lewm{}, longer training & 10\% & 24.0 / 27.3 & 80.7 / 90.0 & 74.7 / 74.0 & 76.0 / 78.0 \\
\method{} & 10\% & 44.7 / 64.0 & 98.0 / 98.7 & 66.0 / 62.0 & 80.0 / 84.7 \\
\bottomrule
\end{tabular}
\end{table}

\section{Motion loss: setup and all results}
\label{app:motion}

\paragraph{Backgrounds.}
Each training episode gets one ADE20K photo, cropped to a square and fixed during the episode and in all training stages; near-duplicate photos are removed, and other photos are used for testing.
On PushT and TwoRoom the photo replaces the white of the image, on Reacher it is mixed into the floor; agent, block, and target keep their colors.
The photo has 30\% strength.
On PushT we first tried full photos, 50\% strength, and blurred photos.
With these, not even an inverse-dynamics loss on true actions made the pusher readable within the first 12,000 steps ($R^2<0$), so we could not use them to compare methods. At 30\% strength it reached $R^2=0.299$, just below the $0.3$ we had set as the bar, and $0.49$ at step 16,000; we continued with it.
This choice used only the true-action and constant-action models.
Reacher and TwoRoom use the same 30\% without a search.

\paragraph{Weight of the loss.}
We measure the encoder gradients after 2,000 steps of \method{} pretraining and set $\lambda_{\mathrm{mot}}$ so that at this point the motion loss contributes $0.3$ (high) or $0.104$ (low) times the gradient of the other losses; the share changes later in training.
PushT, Cube, and TwoRoom with original images use the low value; Reacher and TwoRoom with photos use the high one.
We chose between the two on the evaluation tasks; the second PushT run started after the 1\% result of the first. TwoRoom with photos is the exception: there we fixed the high value ($0.76$) before training and tried no other.
Table~\ref{tab:motion_weights} lists all runs with a fixed weight on PushT and on Reacher with photos.
If each variant gets its own best of the three weights in the first PushT run, the latent action adds $3.0$ points at 1\% labels, 95\% interval $[-1.9, 7.9]$.
Two variants of the high-weight loss on PushT with photos gave similar results: predicting the change from the current embedding alone, with a constant action ($40.2/52.8$), and not letting the motion error train the inverse model ($45.6/58.2$).
Two schedules that change the weight during training were not better on Reacher with photos ($36.2/39.4$ and $6.2/4.6$) or on Cube ($64.8/71.0$ and $64.4/71.0$).

\begin{table}[htbp]
\caption{All fixed weights of the motion loss: success (\%, $\uparrow$) with 1\% / 10\% labels on 500 tasks. Two entries are two pretraining runs. The high and low weights are $\lambda_{\mathrm{mot}}=1.80$ and $0.62$ on PushT, $6.01$ and $2.09$ on PushT with photos, and $1.59$ and $0.55$ on Reacher with photos. On the other original images they are $0.65$ and $0.23$ (Reacher), $0.69$ and $0.24$ (Cube), and about $0.5$ and $0.2$ (TwoRoom). \lewm{} with the motion target uses $2.09$ on PushT and $1.59$ on Reacher.}
\label{tab:motion_weights}
\centering
\small
\setlength{\tabcolsep}{4pt}
\begin{tabular}{llccc}
\toprule
\textbf{Variant} & \textbf{Weight} & \textbf{PushT} & \textbf{PushT, photos} & \textbf{Reacher, photos} \\
\midrule
\methodm{} & high & 47.0 / 53.0, 46.4 / 55.4 & 42.2 / 57.0 & 54.0 / 67.2, 57.4 / 66.0 \\
\methodm{} & low & 55.8 / 66.6, 54.4 / 65.2 & 53.2 / 64.4 & 22.4 / 19.2 \\
\methodm{} & lowest ($0.22$) & 46.2 / --- & --- & --- \\
\midrule
Constant action + motion & high & 39.2 / 50.4, 38.4 / 50.2 & 40.0 / 56.6 & 52.4 / 64.4, 39.6 / 62.6 \\
Constant action + motion & low & 49.6 / 59.6, 45.0 / 55.6 & 42.8 / 59.2 & 6.4 / 13.0 \\
Constant action + motion & lowest ($0.22$) & 52.8 / --- & --- & --- \\
\bottomrule
\end{tabular}
\end{table}

The reference with an inverse-dynamics loss in Table~\ref{tab:motion_main} is \lewm{} trained for 2 epochs on all episodes with their true actions, plus a small network that predicts the action from two consecutive embeddings (loss weight 1, not tuned, one run each).
On Reacher this network stays at chance and the fingertip cannot be read from the encoder ($R^2=-0.05$).
Even from the exact joint angles of the two frames a small network predicts the torque only with an error of $0.36$ of its variance, against $0.03$ from three frames.

\paragraph{Length of the label training.}
Table~\ref{tab:label_length} compares \methodm{} after short and after long label training with \lewm{} trained on the labels alone with the motion target.
The long training is exactly that of \lewm{} and keeps the motion target; the short one of \method{} does not use the target.
On PushT, long training costs $23.0$ points with 1\% labels (95\% interval $[18.4, 27.6]$) and $26.0$ with 10\% ($[21.0, 30.8]$), and \methodm{} ends $15.0$ ($[10.8, 19.2]$) and $19.2$ points ($[14.8, 23.6]$) below \lewm{} with the target.
The pusher is still easy to read from its embedding ($R^2=0.95$ with 1\% labels), so losing track of the agent does not explain this, and we do not know the reason.
On the original PushT images long label training helps \method{}.

\begin{table}[htbp]
\caption{Photo backgrounds: success (\%) on 500 tasks after short and long label training. Short \methodm{} on Reacher is the mean of two pretraining runs; all others are one run.}
\label{tab:label_length}
\centering
\small
\begin{tabular}{llcccc}
\toprule
& & \multicolumn{2}{c}{\textbf{PushT, photos}} & \multicolumn{2}{c}{\textbf{Reacher, photos}} \\
\cmidrule(lr){3-4}\cmidrule(l){5-6}
\textbf{Method} & \textbf{Label training} & 1\% labels & 10\% labels & 1\% labels & 10\% labels \\
\midrule
\lewm{} + $\mathcal L_{\mathrm{mot}}$ & long & 45.2 & 57.6 & 54.8 & 62.0 \\
\methodm{} & short & 53.2 & 64.4 & 55.7 & 66.6 \\
\methodm{} & long & 30.2 & 38.4 & 57.0 & 64.4 \\
\bottomrule
\end{tabular}
\end{table}

\paragraph{Reliability.}
On Reacher with photos, whether a run finds the agent partly depends on chance.
We pretrained further seeds and read the fingertip position from the encoder at regular steps up to halfway through pretraining; some of these runs were stopped earlier.
With the high weight, 6 of 7 runs of \methodm{} (six seeds) reach $R^2\ge0.5$ by then and 5 of 7 reach $0.9$.
In the remaining run we lowered the weight from that point on; it never found the agent and could not plan.
With the low weight, 3 of 5 runs reach $0.5$ and none reaches $0.9$.
Without the motion loss, neither of 2 runs finds the agent.

\paragraph{Agent or photo.}
Table~\ref{tab:swap} extends Figure~\ref{fig:swap} to more label levels and to the models before label training.
The 2{,}000 triplets per environment come from 400 held-out episodes and are the same for every model.
For the main comparison the two frames of an episode lie at least 25 steps apart, and the pusher has moved by at least 60 of 512 pixels or the fingertip by at least a quarter of its reach.
For small pose changes they lie at least 5 steps apart, with less than 20 pixels or 5\% of the reach.
The share depends on the size of the pose change, so 50\% is not a chance level.
We fixed the definition before we computed any result.

\begin{table}[htbp]
\caption{Share of triplets (\%) in which the same pose in front of another photo is closer than another pose in front of the same photo, and linear readout of the agent position. One model per row, with photos.}
\label{tab:swap}
\centering
\small
\resizebox{\linewidth}{!}{%
\begin{tabular}{lcccccc}
\toprule
& \multicolumn{3}{c}{\textbf{PushT}} & \multicolumn{3}{c}{\textbf{Reacher}} \\
\cmidrule(lr){2-4}\cmidrule(l){5-7}
\textbf{Model} & large change & small change & $R^2$ & large change & small change & $R^2$ \\
\midrule
\lewm{}, 1\% labels & 7.1 & 0.0 & $-0.01$ & 13.8 & 0.1 & 0.29 \\
\lewm{}, 10\% labels & 0.1 & 0.0 & $-0.03$ & 0.0 & 0.0 & $-0.04$ \\
\lewm{}, 100\% labels & 0.0 & 0.0 & $-0.02$ & 0.0 & 0.0 & $-0.02$ \\
\method{}, before label training & 0.1 & 0.0 & $-0.04$ & 0.0 & 0.0 & $-0.04$ \\
\method{}, 10\% labels & 0.1 & 0.0 & $-0.02$ & 0.0 & 0.0 & $-0.04$ \\
\methodm{}, before label training & 98.9 & 20.5 & 0.97 & 72.4 & 1.1 & 0.98 \\
\methodm{}, 10\% labels & 98.7 & 9.0 & 0.96 & 59.7 & 0.8 & 0.98 \\
\bottomrule
\end{tabular}}
\end{table}

\paragraph{Cost on Cube.}
On Cube nearly all of the lost success lies in the 204 tasks in which the cube must travel more than 10~cm ($60.3\%\to42.2\%$ at 1\% labels, $74.5\%\to53.4\%$ at 10\%).
With the two weight schedules we also ran the motion loss without latent actions, and success drops there too ($12$ to $18$ points below a constant action), so the loss of success comes from the motion loss itself.
In 198 of the 500 Cube tasks the cube barely has to move, and every model solves almost all of them, which raises all Cube numbers.
TwoRoom at 10\% labels uses the $10\times$ lower encoder learning rate of Table~\ref{tab:macro1_results} for all models in Table~\ref{tab:control_all}.

\section{Pretraining without latent actions, and readout of the agent position}
\label{app:readout}

\paragraph{What each label-free signal adds.}
Table~\ref{tab:control_all} compares four recipes on the same episodes, with the same grounding and the same 500 held-out tasks.
\emph{Constant action} replaces the latent action by a fixed input, so that the model learns from video alone.
The settings differ in how well such plain video pretraining keeps the agent.
\emph{Agent kept:} on TwoRoom, Reacher, and Cube its position can be read almost perfectly from the constant-action encoder, and a constant action stays within 4 points of \method{}, mostly slightly above it. There, latent actions add little to training on the same episodes without them.
\emph{Agent partly lost:} on PushT latent actions raise the readout from $0.66$ to $0.80$ and success by $13$ points at 1\% labels and $20$ at 10\%; the motion loss adds another $25$ and $9$ points.
\emph{Agent lost:} with photos, \method{} stays within 5 points of a constant action and the agent is unreadable; the motion loss makes it readable and restores planning.
The larger gap between the two motion variants on Reacher with photos at 1\% labels comes mostly from one pair of runs, in which the variant without latent actions found the agent late.
On TwoRoom with photos the motion loss restores planning only together with latent actions. Without them the agent is readable after pretraining ($R^2=0.96$), but the short label training, which has no motion loss, erases it ($0.03$ with 1\% labels); with them it stays readable ($0.69$, then $0.73$). This is one run per variant.

\begin{table}[htbp]
\caption{Success (\%, $\uparrow$) with 1\% / 10\% labels at $h=15$ on 500 tasks from held-out episodes. The first row gives the $R^2$ of a linear readout of the agent position from the constant-action encoder before grounding. PushT with original images and Reacher with photos are means of two pretraining runs (constant action on Reacher: one); all others are one run.}
\label{tab:control_all}
\centering
\footnotesize
\setlength{\tabcolsep}{3.2pt}
\resizebox{\linewidth}{!}{%
\begin{tabular}{@{}lccccccc@{}}
\toprule
& \textbf{TwoRoom} & \textbf{Reacher} & \textbf{Cube} & \textbf{PushT} & \makecell{\textbf{PushT,}\\\textbf{photos}} & \makecell{\textbf{Reacher,}\\\textbf{photos}} & \makecell{\textbf{TwoRoom,}\\\textbf{photos}} \\
\midrule
Agent readable from plain video, $R^2$ & 1.00 & 1.00 & 0.97 & 0.66 & $\approx0$ & $\approx0$ & $\approx0$ \\
\midrule
Constant action & 98.2 / 99.2 & 63.0 / 59.4 & 80.8 / 88.2 & 16.6 / 37.3 & 4.6 / 4.4 & 5.2 / 4.6 & 39.2 / 46.4 \\
\method{} & 96.8 / 96.2 & 61.4 / 63.0 & 78.0 / 85.0 & 30.0 / 57.3 & 6.0 / 6.6 & 5.3 / 5.5 & 34.6 / 41.4 \\
Constant action + motion loss & --- & 69.0 / 62.8 & --- & 47.3 / 57.6 & 42.8 / 59.2 & 46.0 / 63.5 & 41.6 / 42.4 \\
\methodm{} & 95.4 / 93.4 & 58.8 / 62.4 & 70.6 / 77.0 & 55.1 / 65.9 & 53.2 / 64.4 & 55.7 / 66.6 & 94.4 / 94.0 \\
\bottomrule
\end{tabular}}
\end{table}

\paragraph{Readout of all recipes.}
Table~\ref{tab:readout_all} reports how well the agent position can be read from each encoder of Table~\ref{tab:control_all} after label-free pretraining.
We fit a ridge regression from the CLS embedding to the position (pusher, dot, fingertip, or gripper) on 6,144 frames of training episodes and report $R^2$ on 2,048 frames of held-out episodes; with photos, the test frames also have new photos.
The motion loss makes the agent readable wherever it was lost.
A higher readout does not always mean better planning: on PushT the motion loss without latent actions gives the highest readout, but not the highest success.

\begin{table}[htbp]
\caption{Linear readout of the agent position ($R^2$, $\uparrow$) after label-free pretraining, before any action label is used. Two values are two pretraining runs.}
\label{tab:readout_all}
\centering
\small
\setlength{\tabcolsep}{4pt}
\resizebox{\linewidth}{!}{%
\begin{tabular}{lccccccc}
\toprule
\textbf{Pretraining} & \textbf{TwoRoom} & \textbf{Reacher} & \textbf{Cube} & \textbf{PushT} & \makecell{\textbf{PushT,}\\\textbf{photos}} & \makecell{\textbf{Reacher,}\\\textbf{photos}} & \makecell{\textbf{TwoRoom,}\\\textbf{photos}} \\
\midrule
Constant action & 1.00 & 1.00 & 0.97 & 0.64, 0.69 & $-0.02$ & $-0.04$ & 0.00 \\
\method{} & 1.00 & 0.98 & 0.98 & 0.78, 0.82 & $-0.04$ & $-0.04$, $-0.03$ & $-0.01$ \\
Constant action + motion loss & --- & 1.00 & --- & 0.95, 0.95 & 0.98 & 0.98, 0.95 & 0.96 \\
\methodm{} & 1.00 & 0.99 & 0.99 & 0.91, 0.91 & 0.97 & 0.98, 0.98 & 0.69 \\
\bottomrule
\end{tabular}}
\end{table}

\paragraph{PushT variants.}
For the ablations we use a stronger probe, a network with one hidden layer on standardized embeddings, chosen by three-fold cross-validation over episodes and tested on 7,476 frames of 1,869 held-out episodes.
Table~\ref{tab:readout_variants} shows that success follows the pusher readout (rank correlation $0.95$, computed before rounding).
A constant action fits this picture: with the linear probe of Table~\ref{tab:readout_all} its two runs reach $0.64$ and $0.69$ and solve $33.2$ and $41.4\%$ of the tasks, against $0.78$ and $0.82$ and $56.4$ and $58.2\%$ for \method{} (a third run, in Table~\ref{tab:pusht_controls}, solves $56.6\%$).
The block, which is large, can be read about equally well in every variant except the one without a codebook.

\begin{table}[htbp]
\caption{Readout ($R^2$, small neural probe) before grounding and planning success (\%) with 10\% labels on 500 held-out tasks, for eleven PushT variants with one pretraining run each.}
\label{tab:readout_variants}
\centering
\small
\begin{tabular}{lccc}
\toprule
\textbf{Variant} & \textbf{Pusher} & \textbf{Block} & \textbf{Success} \\
\midrule
\method{}, $K=16$ & 0.91 & 0.97 & 60.0 \\
Without JEPA loss & 0.91 & 0.97 & 59.0 \\
\method{}, $K=64$ & 0.88 & 0.96 & 56.4 \\
Detached prediction gradient & 0.89 & 0.97 & 55.2 \\
\method{}, $K=128$ & 0.88 & 0.96 & 54.0 \\
\method{}, $K=8$ & 0.89 & 0.97 & 51.8 \\
Inverse-model gradients stop at the encoder & 0.80 & 0.95 & 43.4 \\
Separate IDM & 0.76 & 0.95 & 40.8 \\
Codes of a finished \method{} model, no inverse-model gradient & 0.74 & 0.96 & 28.2 \\
Without LAM & 0.73 & 0.95 & 23.0 \\
No codebook & 0.42 & 0.55 & 17.2 \\
\bottomrule
\end{tabular}
\end{table}

\section{Latent-code utilization and transition analysis}
\label{app:latent_code_analysis}

\paragraph{Effective vocabulary.}
For held-out assignment frequencies $p_j$, we compute occupied entries and effective count
\begin{equation}
H(k) = -\sum_{j:p_j>0} p_j \log_2 p_j,
\qquad
K_{\mathrm{eff}} = 2^{H(k)},
\end{equation}
which equals $K$ under uniform usage and approaches 1 under collapse.
All variants in Table~\ref{tab:code_utilization_detail} are evaluated on the same 7,476 transitions from 1,869 held-out PushT episodes at the two-epoch pretraining checkpoint.

\begin{table}[htbp]
\centering
\small
\caption{Matched pre-grounding PushT vocabulary usage ($K=64$ component variants and codebook sweep).}
\label{tab:code_utilization_detail}
\begin{tabular}{@{}lrrrr@{}}
\toprule
\textbf{Variant} & \textbf{Occupied} & $K_{\mathrm{eff}}$ & $K_{\mathrm{eff}}/K$ (\%) & \textbf{Top-3 mass (\%)} \\
\midrule
\method{} & 64 & 61.53 & 96.1 & 6.7 \\
Without LAM & 64 & 61.24 & 95.7 & 7.9 \\
Without JEPA & 63 & 44.96 & 70.3 & 18.0 \\
Detached prediction gradient & 64 & 62.28 & 97.3 & 6.7 \\
Separate IDM & 8 & 3.70 & 5.8 & 94.4 \\
Gradient-updated VQ & 17 & 10.04 & 15.7 & 45.8 \\
\midrule
\method{}, $K=8$ & 8 & 7.90 & 98.7 & 43.5 \\
\method{}, $K=16$ & 16 & 15.68 & 98.0 & 24.2 \\
\method{}, $K=128$ & 128 & 121.97 & 95.3 & 4.3 \\
\bottomrule
\end{tabular}
\end{table}

\paragraph{Physical-transition probes.}
We compare nonlinear probes predicting one-step object pose changes $(\Delta x, \Delta y, \Delta \theta)$ from the current physical state alone versus the current physical state concatenated with the one-hot inferred discrete code ($K=16$) from the frozen IDM.
Probe hyperparameters are selected on a development split and evaluated on 7,476 held-out PushT transitions (Table~\ref{tab:code_physical_probe}).

\begin{table}[htbp]
\centering
\small
\caption{Held-out physical-transition probe RMSE on PushT ($K=16$). Adding the inferred discrete code reduces displacement error across all three object coordinates.}
\label{tab:code_physical_probe}
\begin{tabular}{@{}lrrr@{}}
\toprule
\textbf{Target} & \textbf{State only} & \textbf{State + code} & \textbf{Reduction} \\
\midrule
Object $\Delta x$ (pixels) & 1.6457 & 1.5330 & 6.8\% \\
Object $\Delta y$ (pixels) & 1.8074 & 1.6815 & 7.0\% \\
Object $\Delta \theta$ (radians) & 0.02567 & 0.02282 & 11.1\% \\
\bottomrule
\end{tabular}
\end{table}

\begin{figure}[htbp]
\centering
\includegraphics[width=\linewidth]{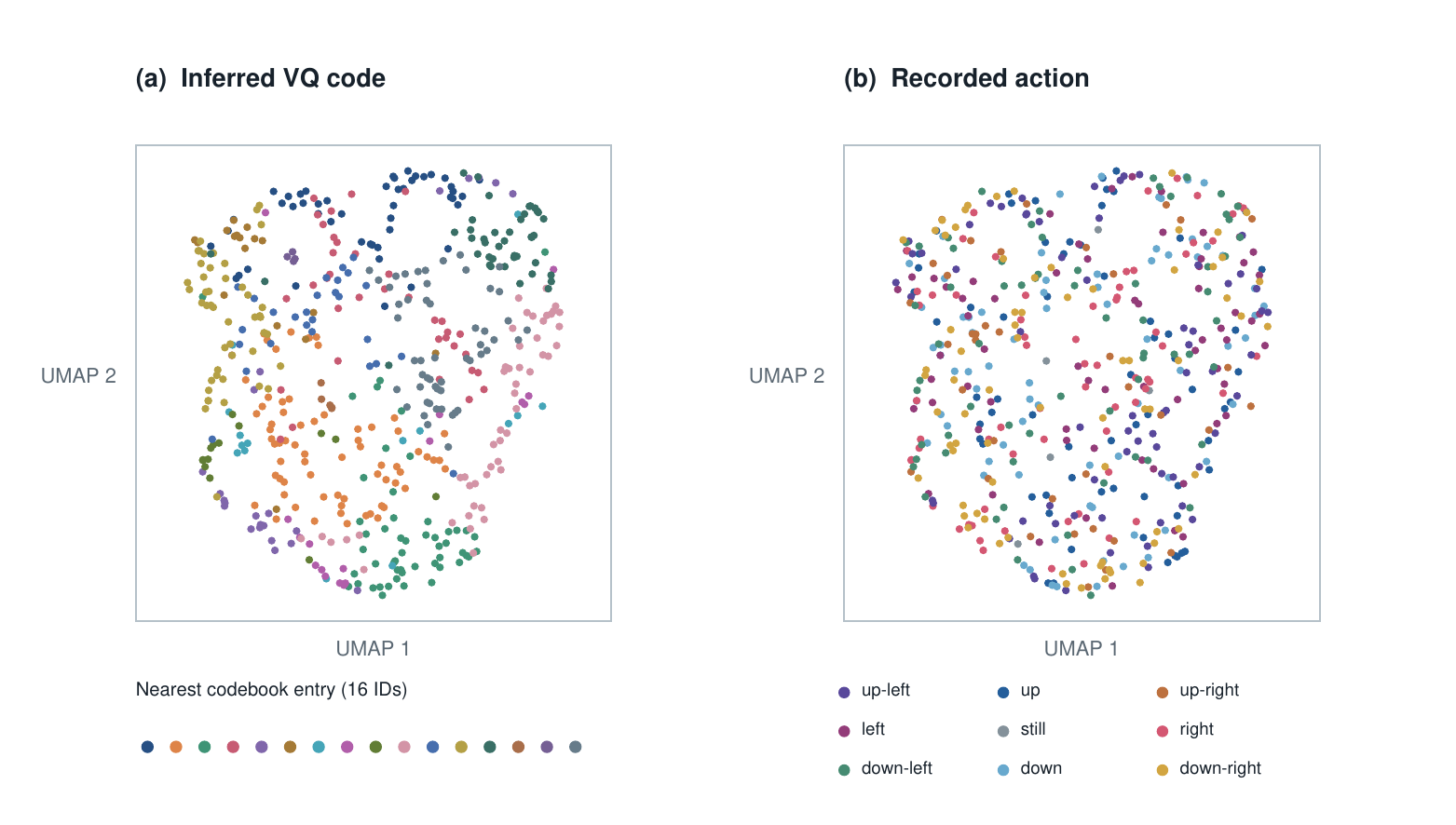}
\caption{Unsupervised UMAP projection of continuous 24-dimensional IDM latents across 518 visibly changing PushT transitions from diverse scenes, colored by (a) assigned discrete code and (b) coarse recorded action direction.}
\label{fig:pusht_global_transition_umap}
\end{figure}

\paragraph{Local pose perturbations vs.\ pooled recorded transitions.}
Figure~\ref{fig:pusht_local_pose_pca} in Section~\ref{sec:results:codes} compares \method{} after label-free pretraining with \lewm{} after two epochs on all labels. It holds a single PushT starting scene fixed and moves either the T block or the pusher across a $21\times 21$ offset grid ($-40$ to $+40$ pixels in 4-pixel steps), projecting the 192-dimensional encoder embeddings with PCA.
Figure~\ref{fig:pusht_global_transition_umap} complements this by projecting 518 visibly changing recorded transitions pooled across 15 diverse episode windows (after excluding 506 static pairs from a 1,024-transition sample) with a single unsupervised UMAP embedding (Euclidean distance, 30 neighbors, minimum distance 0.1).
Panel (a) forms clean neighborhoods by assigned codebook entry, but in panel (b) coarse recorded motor-action directions remain mixed across distinct scenes and contact configurations.

\paragraph{Use by the dynamics predictor.}
Holding observation history and target fixed on 512 held-out windows, we replace the inferred code with a different code drawn from the transition with the nearest physical state in another episode (Appendix Table~\ref{tab:code_predictor_substitution}).
Next-state embedding prediction error \emph{increases} in $90.8\%$ of windows ($465/512$), with comparable increases under frequency-matched random sampling and codebook-distance-matched swaps.
While local perturbations from a fixed scene produce smooth latent structure (Figure~\ref{fig:pusht_local_pose_pca}), recorded transitions pooled across diverse scenes remain mixed in global UMAP projections (Appendix Figure~\ref{fig:pusht_global_transition_umap}).
We therefore do not claim global semantic action labels for individual codes: grounding discards the IDM and codebook entirely, and the codes' role during pretraining is to enforce action-conditioned dynamics and regularize the visual encoder.

\paragraph{Controlled predictor substitutions.}
On 512 held-out windows for frozen \method{} ($K=64$), we keep the observation history and target fixed and substitute only the quantized action vector with (i) a different code from the nearest-current-state donor in another episode, (ii) a code sampled from training code frequencies, or (iii) a code matched to the donor replacement's codebook distance.
Table~\ref{tab:code_predictor_substitution} reports the mean normalized Euclidean prediction error increase; similar-current-state substitution increases prediction error in 465/512 windows ($90.8\%$).

\begin{table}[htbp]
\centering
\small
\caption{Code substitution in the frozen \method{} ($K=64$) dynamics predictor across 512 held-out windows. Repeating the original vector produces zero change.}
\label{tab:code_predictor_substitution}
\begin{tabular}{@{}lrr@{}}
\toprule
\textbf{Replacement} & \textbf{Changed windows} & \textbf{Normalized error increase} \\
\midrule
Similar-current-state donor & 512 & $0.0374$ \\
Training-frequency sample & 505 & $0.0347$ \\
Codebook-distance matched & 512 & $0.0325$ \\
Original vector (identity) & 0 & $0.0000$ \\
\bottomrule
\end{tabular}
\end{table}

\section{Broader impact and reproducibility}
\label{app:broader}

\paragraph{Broader impact.}
Action-label-free world-model pretraining could lower data-collection barriers for robotic planning by leveraging large video datasets without synchronized teleoperation logs.
At the same time, deploying learned world models in physical systems requires rigorous safety validation; our current evidence is limited to simulated benchmarks, and the required limited-label grounding stage provides a natural supervision checkpoint prior to deployment.

\paragraph{Reproducibility.}
\label{app:reproducibility}
Full model, pretraining, grounding, planning, and evaluation code together with exact experiment configurations (data splits, label manifests, frameskip and history settings, optimization schedules, planner budgets, and seeds) will be released publicly with the final paper.

\end{document}